\documentclass[10pt]{article} 
\usepackage[preprint]{tmlr}

\usepackage{amsmath,amsfonts,bm}

\def\eqref#1{equation~\ref{#1}}

\def\1{\bm{1}}

\DeclareMathAlphabet{\mathsfit}{\encodingdefault}{\sfdefault}{m}{sl}
\SetMathAlphabet{\mathsfit}{bold}{\encodingdefault}{\sfdefault}{bx}{n}

\usepackage{hyperref}
\usepackage{wrapfig}
\usepackage{url}
\usepackage{graphicx} 
\usepackage{multirow}
\usepackage{subcaption}
\usepackage{booktabs} 
\usepackage{float}
\usepackage{multirow}
\usepackage{algorithm}
\usepackage{algorithmicx}
\usepackage{algpseudocode}
\usepackage{amsmath, amssymb, amsthm}
\usepackage{xcolor}

\usepackage{enumitem}

\newtheorem{theorem}{Theorem}
\newtheorem{lemma}{Lemma}
\newtheorem{proposition}{Proposition}

\newtheorem{assumption}{Assumption} 
\newtheorem{remark}{Remark}

\title{Extreme-Value Calibrated Q-Learning for Diffusion-Based Offline Reinforcement Learning}

\author{\name Xinming Gao\thanks{Equal contribution.} \email seu24yoki@foxmail.com \\
\addr Southeast University
\AND\name Shangzhe Li\footnotemark[1] \email shangzhe@unc.edu \\
\addr University of North Carolina at Chapel Hill
\AND\name Weitong Zhang \email weitongz@unc.edu \\
\addr University of North Carolina at Chapel Hill}

\def\month{MM}  
\def\year{YYYY} 
\def\openreview{\url{https://openreview.net/forum?id=XXXX}} 

\begin{document}

\maketitle

\begin{abstract}
Offline reinforcement learning (RL) aims to learn effective policies from fixed datasets under distribution shift and uncertain value estimation. Behavior-pretrained diffusion policies can generate data-supported actions, motivating state-dependent refinement of the conservatism used in value learning. We propose an uncertainty-adaptive soft Q-learning framework for diffusion-based offline RL, using Extreme Value Theory (EVT) to connect ensemble dispersion with value aggregation and policy improvement. Under an independent Logistic model for critic-ensemble residuals, the centered ensemble maximum has an asymptotic Gumbel distribution whose state-dependent scale provides an adaptive softmax temperature. For fixed state-dependent temperatures, we establish contraction and unique-fixed-point properties of the behavior-relative soft Bellman operator. Independent, scale-matched Gumbel residuals yield an exact Logistic difference, while a shared-residual construction satisfies a conditional-mean identity for candidate soft values. These identities motivate a finite-ensemble estimator combining L-moments, residual centering, robust median regression, and a variance adjustment. We incorporate the resulting candidate scores and adaptive temperatures into Contrastive Energy Prediction (CEP), enabling uncertainty-aware diffusion-policy guidance without additional critic evaluations during reverse diffusion. Experiments on D4RL benchmarks demonstrate competitive or superior mean performance against strong offline RL baselines, and controlled diagnostics quantify the location and dispersion of the constructed targets.
\end{abstract}

\section{Introduction}

Offline reinforcement learning~(RL) aims to learn an effective policy from a 
fixed dataset without further interaction with the environment. Its central 
challenge is distribution shift: policy improvement may select actions that are 
poorly represented in the dataset, causing inaccurate value estimates to enter 
the Bellman backup and compound over time. Existing methods address this problem 
by constraining the learned policy~\citep{fujimoto2019off,kumar2019stabilizing}, 
regularizing value learning~\citep{kostrikov2021offline}, or constructing 
pessimistic targets from critic ensembles~\citep{an2021uncertainty,bai2022pessimistic}. 
These approaches commonly target settings in which policy optimization can 
propose arbitrary actions, leading to a fixed form of conservatism that is 
applied throughout the state space to control estimation error.

Diffusion models~\citep{ho2020denoising,song2020score} and flow 
matching~\citep{lipman2022flow} introduce a new alternative to policy learning. 
By first fitting the offline behavior distribution through maximum likelihood, 
these expressive generative models can represent complex and multimodal action 
distributions. Their samples can then be refined through value- or energy-based 
guidance while remaining biased toward data-supported regions of the action 
space~\citep{lu2023contrastive,zhang2025energy,liang2026dichotomous}. Prior work has primarily studied this property from the policy side, focusing 
on how to generate or guide high-value actions. Its implications for 
\emph{value learning} motivate a complementary investigation of candidate 
evaluation.

A behavior-pretrained diffusion policy changes the candidate actions evaluated 
in the Bellman backup, making state-dependent value uncertainty central to their 
evaluation. In states where 
the proposed actions are well supported and the critic ensemble agrees, uniformly 
pessimistic aggregation may discard useful policy improvement. In states where the 
critic remains uncertain, sharply selecting the largest predicted value can still 
amplify estimation error. This tension leads to the central research question of 
this work:
\begin{center}
    \emph{How should soft $Q$-learning use uncertainty to determine how strongly it favors high-value actions proposed by a behavior-pretrained diffusion policy?}
\end{center}

We answer this question with an uncertainty-adaptive soft $Q$-learning framework
for diffusion-based offline RL. The key idea is to model ensemble dispersion and
use its state-dependent scale to set the soft Bellman temperature. Under a
state-conditioned Logistic model with independent ensemble residuals, Extreme
Value Theory~(EVT) gives an asymptotic Gumbel law for the centered ensemble
maximum. Its scale $\beta(s)$ captures the dispersion of the ensemble extrema
and serves as an adaptive softmax temperature. Consequently, the backup becomes
sharper when the critics agree and softer when their high-value predictions are
more dispersed. We formalize the resulting behavior-relative soft Bellman
operator and show that, for a fixed state-dependent temperature, it retains the
contraction and unique-fixed-point properties of standard soft
$Q$-learning~\citep{haarnoja2017reinforcement}.

The EVT perspective also guides the construction of Bellman targets.
In an ideal Gumbel model, maximizing over candidate actions gives a state-level
extremal residual, and an independent action-level residual with matching scale
yields a Logistic difference. A shared-residual value target has conditional
mean equal to the candidate soft value. These identities motivate finite-ensemble
estimates based on L-moments and removal of the finite-candidate maximization
offset. We fit the resulting value targets with median regression to reduce
sensitivity to large residuals, and include a variance adjustment motivated by
the Gaussian exponential-moment identity. This construction uses ensemble
locations, scales, and variances to form state-dependent value-learning targets.

The same uncertainty-adaptive quantities are used for policy improvement. We 
adopt Contrastive Energy Prediction~(CEP)~\citep{lu2023contrastive} and replace 
its fixed soft energy labels with weights computed from our variance-corrected 
candidate values and state-dependent temperature. For fixed candidate scores,
larger temperatures produce flatter guidance weights, while smaller temperatures
place greater weight on the best estimated actions. Standard CEP training incorporates these targets into a learned energy model,
which guides the reverse-diffusion trajectory without requiring additional
critic evaluations at intermediate sampling steps.

Our main contributions are summarized as follows:
\begin{itemize}[leftmargin=*, labelsep=0.5em]
    \item \textbf{Uncertainty-adaptive soft Bellman operator.}
    We use the scale of critic-ensemble extrema as a state-dependent temperature
    and define the corresponding behavior-relative soft Bellman operator. For a
    fixed temperature function, this operator is a contraction and admits a unique
    fixed point.

    \item \textbf{EVT-motivated stochastic Bellman targets.}
    Under a Logistic ensemble model, we derive Gumbel asymptotics and establish
    target identities for independent, scale-matched Gumbel residuals and shared
    candidate residuals. These identities motivate finite-ensemble targets based
    on L-moments, residual centering, robust median regression, and a variance
    adjustment.

    \item \textbf{Uncertainty-adaptive diffusion-policy improvement.}
    We incorporate the corrected value estimates and learned state-dependent 
    temperature into CEP target weights, obtaining policy guidance that adapts 
    its sharpness to critic uncertainty while retaining the standard CEP training 
    and sampling procedure.
\end{itemize}

Extensive experiments on D4RL benchmarks show that our method achieves superior 
or competitive performance against strong offline RL baselines.




\section{Related Work}
\label{sec:related-work}

\paragraph{Offline Reinforcement Learning.} Offline reinforcement learning learns a policy from a fixed dataset without further environment interaction; its central challenge is distributional shift, which induces extrapolation error and value overestimation on out-of-distribution (OOD) actions~\citep{fujimoto2019off}. Existing methods mitigate this issue through behavior regularization or support constraints~\citep{fujimoto2019off,kumar2019stabilizing,wu2019behavior,fujimoto2021minimalist} and advantage-weighted regression~\citep{peng2019advantage,nair2020awac}, through pessimistic value learning~\citep{kumar2020conservative,yu2021combo} or model-based disagreement penalties~\citep{yu2020mopo,kidambi2020morel}, through in-sample value learning that avoids querying OOD actions~\citep{kostrikov2021offline,garg2023extreme,xu2023implicitvr,mao2024doubly,gao2026quantile}, or through sequence modeling~\citep{chen2021decision,janner2021sequence}.

Complementary to these algorithmic developments, a recent line of work 
adopts expressive generative models as the policy representation. Diffusion models were first applied to trajectory-level planning~\citep{janner2022diffuser,ajay2022conditional} and later as action-space policies steered by value functions, either by backpropagating $Q$-gradients through sampling~\citep{wang2022diffusion,kang2023efficient,psenka2024qsm} 
or by sampling from the energy-guided distribution via learned intermediate energies~\citep{lu2023contrastive}, energy-weighted diffusion and flow-matching losses~\citep{zhang2025energy,park2025flow}, or classifier-free 
guidance~\citep{zheng2023guided}; related approaches use a diffusion behavior model as a policy regularizer~\citep{chen2023score}, as a candidate sampler for implicit policies~\citep{chen2023offline,hansen2023idql,liang2026dichotomous}, or as a synthetic data generator \citep{lu2023synthetic,li2024diffstitch,li2024augmenting}. 

Our work develops the value-learning implications of generative policies: building 
on the CEP architecture~\citep{lu2023contrastive}, we design an uncertainty-adaptive 
soft $Q$-learning framework that evaluates the Bellman backup on candidate 
actions sampled from the behavior-pretrained diffusion policy, letting 
critic-ensemble uncertainty determine how strongly the backup favors 
high-value candidates, so that the backup sharpens where the critics agree 
and softens where they disagree.

\paragraph{Uncertainty Quantification in Value Estimation.} Ensemble methods are the standard tool for estimating the epistemic 
uncertainty of learned value 
functions~\citep{lakshminarayanan2017simple,osband2016deep,peer2021ensemble,chen2021random}. 
In offline RL, ensemble disagreement is typically converted into pessimism: 
lower-confidence-bound value iteration is provably efficient under partial 
coverage~\citep{jin2021pessimism,rashidinejad2021bridging}, 
and practical algorithms truncate or penalize value estimates based on 
ensemble 
spread~\citep{an2021uncertainty,ghasemipour2022msg,bai2022pessimistic}. 
A complementary line models the full distribution of returns rather than 
the spread of its 
estimate~\citep{bellemare2017distributional,dabney2018distributional,dabney2018iqn}, 
and extreme-value theory has been used to model the error of the maximum
value directly~\citep{garg2023extreme}. Quantile $Q$-learning combines temperature
estimation and quantile regression for in-sample value learning~\citep{gao2026quantile}.
Our method connects ensemble-based uncertainty estimation with extreme-value
modeling: it estimates state-dependent scales from critic-ensemble L-moments
and uses them in diffusion-candidate backups and CEP guidance. The Logistic
ensemble model relates these scales to Gumbel extrema, while the finite estimator
combines the resulting residual statistics with candidate-specific empirical
variances.

\section{Preliminaries}
\label{sec:preliminaries}
The problem is formulated as a Markov decision process (MDP), represented by the tuple
$(\mathcal{S}, \mathcal{A}, \mathcal{P}, r, \gamma)$, where $\mathcal{S}$ denotes the state space,
$\mathcal{A}$ denotes the action space, $\mathcal{P}:\mathcal{S}\times\mathcal{A}
\rightarrow\Delta_{\mathcal{S}}$ specifies the transition dynamics,
$r:\mathcal{S}\times\mathcal{A}\rightarrow\mathbb{R}$ is the reward function, and
$\gamma\in[0,1)$ is the discount factor. The objective is to learn a policy
$\pi:\mathcal{S}\rightarrow\Delta_{\mathcal{A}}$ that maximizes the expected cumulative discounted return~\citep{sutton2018reinforcement}. Following the maximum-entropy RL framework~\citep{haarnoja2017reinforcement,haarnoja2018soft}, we define the soft action-value function as
\begin{equation}
Q(s,a)
=
r(s,a)
+
\gamma
\mathbb{E}_{s'\sim\mathcal{P}(\cdot\mid s,a)}
\left[V(s')\right],
\end{equation}
where the corresponding soft state-value function is expressed as:
\begin{equation}
V(s)
=
\alpha
\log
\int_{\mathcal{A}}
\exp\left(\frac{Q(s,a)}{\alpha}\right)
\mathrm{d}a,
\end{equation}
and $\alpha>0$ is the temperature parameter controlling the trade-off between reward maximization and policy entropy. In offline RL, policy learning is performed solely using a fixed dataset $\mathcal{D}$ without additional interaction with the environment. Specifically, $\mathcal{D}$ consists of $N$ trajectories $\{\tau_i\}_{i=1}^{N}$ collected by a behavior policy $\mu$, where each trajectory is composed of a sequence of transitions, i.e.,
\begin{equation}
\tau_i
=
{(s_t,a_t,r_t,s_{t+1})}_{t=0}^{H_i-1}.
\end{equation}
The goal is to learn a high-performing policy from this fixed dataset while mitigating the distribution shift between the learned policy and the behavior policy. When the maximum-entropy objective is regularized relative to the behavior policy $\mu$, the corresponding soft value function becomes
\begin{equation}
V(s)
=
\alpha
\log
\int_{\mathcal{A}}
\mu(a\mid s)
\exp\left(\frac{Q(s,a)}{\alpha}\right)
\mathrm{d}a,
\end{equation}
which induces the energy-guided policy
\begin{equation}
\pi(a\mid s)
=
\frac{
\mu(a\mid s)
\exp\left(Q(s,a)/\alpha\right)
}{
\int_{\mathcal{A}}
\mu(\tilde a\mid s)
\exp\left(Q(s,\tilde a)/\alpha\right)
\mathrm{d}\tilde a
}
\propto
\mu(a\mid s)
\exp\left(\frac{Q(s,a)}{\alpha}\right).
\end{equation}
This formulation is particularly suitable for generative policies in offline RL, as it improves the policy toward high-value actions while retaining the behavior distribution as a prior.

\subsection{Diffusion Models and Policy Reparameterizations}

Diffusion models~\citep{ho2020denoising,song2020score} are a class of generative models that learn complex data distributions from finite datasets through a progressive noising and denoising process. Specifically, the forward diffusion process gradually transforms data samples $\boldsymbol{a}_0 \sim q_0(\boldsymbol{a})$ into Gaussian noise $\boldsymbol{a}_T \sim \mathcal{N}(0,\tilde{\sigma}^2\mathbf{I})$. At an intermediate time $t$, the perturbed sample follows
\begin{equation}
q_{t0}(\boldsymbol{a}_t \mid \boldsymbol{a}_0)
=
\mathcal{N}\left(
\boldsymbol{a}_t
\mid
\alpha_t \boldsymbol{a}_0,
\sigma_t^2 \mathbf{I}
\right),
\end{equation}
where $\alpha_t,\sigma_t>0$ are time-dependent coefficients that specify the noise schedule. Sampling from the learned distribution can be characterized by the probability-flow ordinary differential equation~\citep{song2020score},
\begin{equation}
\frac{\mathrm{d}\boldsymbol{a}_t}{\mathrm{d}t}
=
f(t)\boldsymbol{a}_t
-
\frac{1}{2}g^2(t)
\nabla_{\boldsymbol{a}_t}\log q_t(\boldsymbol{a}_t),
\end{equation}
where
$f(t)=\frac{\mathrm{d}\log\alpha_t}{\mathrm{d}t}$ and
$g^2(t)=\frac{\mathrm{d}\sigma_t^2}{\mathrm{d}t}
-2f(t)\sigma_t^2$.
Since the score function
$\nabla_{\boldsymbol{a}_t}\log q_t(\boldsymbol{a}_t)$
is unknown, it is estimated through a neural network, commonly parameterized as a noise predictor
$\epsilon_\theta(\boldsymbol{a}_t,t)$. The model is trained using the denoising objective
\begin{equation}
\mathcal{L}_{\mathrm{diff}}(\theta)
=
\mathbb{E}_{t,\boldsymbol{a}_0,\boldsymbol{\epsilon}}
\left[
\Vert
\epsilon_\theta(\boldsymbol{a}_t,t)
-
\boldsymbol{\epsilon}
\Vert_2^2
\right],
\qquad
\boldsymbol{a}_t
=
\alpha_t\boldsymbol{a}_0
+
\sigma_t\boldsymbol{\epsilon},
\quad
\boldsymbol{\epsilon}\sim\mathcal{N}(0,\mathbf{I}).
\label{eqn:diff}
\end{equation}

In the context of offline RL, prior works~\citep{wang2022diffusion,lu2023contrastive} parameterize the policy $\pi(a\mid s)$ using a conditional diffusion model. The diffusion policy is first pretrained on the offline dataset $\mathcal{D}$ using the objective in Eq.~\ref{eqn:diff}, conditioned on the state $s$, so that its action distribution approximates the behavior policy $\mu(a\mid s)$. This behavioral-cloning initialization provides a distribution-aware warm start that captures the potentially complex and multimodal action distribution in the offline data. The pretrained diffusion policy can then be further optimized using a learned Q-function to favor high-value actions while controlling deviation from the support of the offline dataset.


\subsection{Extreme Value Theory (EVT)}

Extreme Value Theory (EVT) characterizes the limiting behavior of extrema of random variables. Let $X_1,\dots,X_n$ be i.i.d.\ random variables drawn from a distribution $F$, and define the maximum order statistic as $M_n=\max\{X_1,\dots,X_n\}$. According to the Fisher--Tippett--Gnedenko theorem~\citep{fisher1928limiting}, if $F$ belongs to the Gumbel maximum domain of attraction, which includes many light-tailed distributions such as Gaussian and Logistic distributions~\citep{dehaan2006extreme,resnick2008extreme}, there exist normalizing constants $a_n>0$ and $b_n$ such that
\begin{equation}
    \lim_{n\to\infty}
    \mathbb{P}\left(
        \frac{M_n-b_n}{a_n}\leq x
    \right)
    =
    \exp\!\left(-e^{-x}\right),
\end{equation}
i.e., the normalized maximum converges in distribution to the standard Gumbel distribution $\mathcal{G}(0,1)$. A key property of the Gumbel distribution used in our development is the \emph{Gumbel-max identity}:
\begin{lemma}[\citealt{Gumbel1935Valeurs}]
\label{lemma:gumbel-softmax}
Let $\alpha_1,\dots,\alpha_K\in\mathbb{R}$ and
$g_1,\dots,g_K\stackrel{\mathrm{i.i.d.}}{\sim}\mathcal{G}(0,\beta)$.
Then
\begin{equation}
    \max_{j\in\{1,\dots,K\}}
    \left\{\alpha_j+g_j\right\}
    \overset{d}{=}
    \beta\log\sum_{j=1}^{K}
    \exp\!\left(\frac{\alpha_j}{\beta}\right)
    + g,
    \qquad
    g\sim\mathcal{G}(0,\beta).
\end{equation}
\end{lemma}
\begin{proof}
    See Appendix~\ref{subsec:proof-lemma-1}.
\end{proof}

Together, the Fisher--Tippett--Gnedenko theorem and the Gumbel-max identity establish a connection between extreme-value statistics and the log-sum-exp operator. This connection provides the theoretical basis for our subsequent use of softmax aggregation to characterize extrema of ensemble $Q$-value estimates.

\section{Uncertainty-Adaptive Soft $Q$-Learning with Diffusion Policies}
\label{sec:method}


We focus on value function estimation in offline RL with diffusion policies, where estimated values guide both Bellman backups and policy improvement. Pessimistic estimation mitigates overestimation caused by distribution shift \citep{kumar2020conservative}, while excessive conservatism can restrict generalization when the dataset provides limited coverage of optimal actions \citep{mao2024doubly}. A diffusion policy pretrained through behavior cloning generates candidate actions informed by the offline behavior distribution. Differences in dataset coverage and critic agreement lead to varying levels of confidence in these candidate values across states, motivating a regularization strength that adapts to local uncertainty. To evaluate these candidates, we develop an uncertainty-adaptive estimator based on EVT, which uses critic-ensemble dispersion as a proxy for value-estimation uncertainty. The resulting state-dependent temperature controls how strongly the soft backup favors high-value candidates, providing stronger regularization in uncertain regions and sharper action weighting in confident regions. This connects ensemble uncertainty to candidate aggregation and supplies the value estimates used for diffusion-policy improvement.

\subsection{Measuring the Epistemic Uncertainty of Critic Ensemble}
\label{sec:ensemble-model}

Prior work uses ensembles of $Q$-functions for uncertainty-aware offline RL \citep{an2021uncertainty,bai2022pessimistic}. Given $N$ neural networks $\{Q_i\}_{i=1}^N$, these methods mitigate distribution-shift-induced overestimation by taking the minimum prediction or subtracting an uncertainty penalty based on the empirical standard deviation at each state-action pair $(s,a)$.

We characterize ensemble dispersion through EVT, beginning with a state-conditioned assumption on estimation noise:

\begin{assumption}[State-Conditioned Logistic Ensemble Model]
\label{ass:dist}
For any fixed state-action pair $(s,a)$, the ensemble estimates $\{Q_i(s,a)\}_{i=1}^N$ decompose as
\begin{equation}
    Q_i(s,a)=\bar Q(s,a)+\epsilon_i(s,a),
    \qquad \epsilon_i(s,a)\overset{\mathrm{iid}}{\sim}\mathcal L(0,\beta(s)),
\end{equation}
where $\bar Q(s,a)$ is a deterministic location and $\beta(s)>0$ is a state-conditioned scale.
\end{assumption}

\begin{remark}
The Logistic location-scale model specifies the critic parent distribution used by the estimator. Its marginal scale depends on the state, while the action argument identifies each residual. Cross-action and temporal independence are stated separately in the corresponding residual identities. Under this model, the ensemble standard deviation is $\sigma(s)=\pi\beta(s)/\sqrt{3}$.
\end{remark}

Under Assumption~\ref{ass:dist}, the ensemble maximum $M_N(s,a)=\max_{1\le i\le N}Q_i(s,a)$ admits a Gumbel limit with an explicit normalizer.

\begin{lemma}[Asymptotic Ensemble Maxima~\citep{fisher1928limiting,gnedenko1943distribution,dehaan2006extreme}]
\label{lem:ensemble-maxima}
Under Assumption~\ref{ass:dist}, set $b(s,N)=\beta(s)\log N$. As $N\to\infty$,
\begin{equation}
    M_N(s,a)-b(s,N)
    \;\xrightarrow{d}\;
    \mathcal G\bigl(\bar Q(s,a),\beta(s)\bigr),
\end{equation}
where $\mathcal G(\mu,\eta)$ denotes the Gumbel distribution with location $\mu$ and scale $\eta>0$. The limiting scale is the Logistic parent scale $\beta(s)$.
\end{lemma}

Lemma~\ref{lem:ensemble-maxima} connects the dispersion of ensemble predictions to that of their centered maximum. The proof and finite-ensemble expectation are given in Appendix~\ref{subsec:proof-ensemble-maxima}.
For $X\sim\mathcal G(\mu,\eta)$, $\mathbb E[X]=\mu+\omega\eta$, where $\omega\approx0.5772$ is the Euler--Mascheroni constant. Writing $H_n=\sum_{i=1}^n i^{-1}$ and $H_0=0$, the Logistic model gives
\begin{equation}
    \mathbb E[M_N(s,a)]-\bar Q(s,a)
    =\beta(s)H_{N-1}
    =b(s,N)+\omega\beta(s)+O\!\left(\frac{\beta(s)}{N}\right).
\end{equation}
We use the limiting mean offset to define the soft-value parameterization
\begin{equation}
    \label{eq:q-soft}
    Q_{\mathrm{soft}}(s,a)\triangleq\bar Q(s,a)+\omega\beta(s).
\end{equation}
The scale $\beta(s)$ serves as a state-dependent temperature, linking ensemble dispersion to the strength of soft value aggregation. The action-level extremal residual is
\begin{equation}
    \label{eq:extremal-residual-main}
    g_N(s,a)\triangleq M_N(s,a)-b(s,N)-\bar Q(s,a),
\end{equation}
which converges to $\mathcal G(0,\beta(s))$. For the ideal residual identities below, write $g(s,a)\sim\mathcal G(0,\beta(s))$ for this limiting model. Here, zero refers to the Gumbel location; its limiting mean is $\omega\beta(s)$. Lemma~\ref{lem:action-extremal-residual} in Appendix~\ref{sec:proof-bellman-target} gives the residual characterization.

\subsection{State-Dependent Temperature for Soft Bellman Operators}
\label{sec:soft-backup}

Given the $Q$-function ensemble and the uncertainty quantification tools introduced in the previous subsection, we now derive the Bellman backup for soft $Q$-learning under this ensemble formulation. Using the behavior-relative soft value function \citep{haarnoja2017reinforcement}, substituting $Q_{\mathrm{soft}}(s,a')=\bar{Q}(s,a')+\omega\beta(s)$ gives
\begin{equation}
\label{eq: v_soft}
V_{\mathrm{soft}}(s)
=
\underbrace{
\beta(s)\log\int_{\mathcal{A}}
\exp\left(\frac{\bar{Q}(s,a')}{\beta(s)}\right)
\mu(\mathrm{d}a'\mid s)
}_{\displaystyle \bar{V}(s)}
+ \omega\beta(s).
\end{equation}
Thus, the soft value function decomposes into a location-dependent component $\bar{V}(s)$ and an uncertainty-dependent additive offset $\omega\beta(s)$. In this case, we can re-write the standard soft Bellman equation $Q_{\mathrm{soft}}(s,a)=r(s,a)+\gamma\,\mathbb{E}_{s'\sim p(\cdot\mid s,a)}[V_{\mathrm{soft}}(s')]$ with the location parameter of the $Q$-function ensemble:
\begin{equation}
    \label{eq:sql-bar}
    \bar{Q}(s,a) + \omega\,\beta(s)
    \;=\;
    r(s,a) + \gamma\,\mathbb{E}_{s'\sim p(\cdot\mid s,a)}\!\bigl[\bar{V}(s') + \omega\,\beta(s')\bigr].
\end{equation}

The well-posedness of iteratively applying Eq.~\ref{eq:sql-bar} is established by contraction properties of the associated Bellman operators.
Let $\mathcal{B}(\mathcal{S}\times\mathcal{A})$ denote the Banach space of
bounded measurable functions
$f:\mathcal{S}\times\mathcal{A}\to\mathbb{R}$, equipped with the supremum norm
$\|\cdot\|_\infty$. Assume bounded measurable rewards and measurable probability kernels $p(\mathrm ds'\mid s, a)$ and $\mu(\mathrm da\mid s)$. Throughout the operator analysis, fix $\mu$ and a measurable temperature satisfying $0<\beta(s)\le\beta_{\max}<\infty$. The normalized behavior reference gives finite log partitions for every bounded $f$.

For any $f\in\mathcal{B}(\mathcal{S}\times\mathcal{A})$, define the
state-dependent soft value functional
\begin{equation}
\label{eq:state-dependent-soft-value}
\mathcal{V}_{\beta}[f](s)
\triangleq
\beta(s)
\log
\int_{\mathcal{A}}
\exp\left(
    \frac{f(s,a)}{\beta(s)}
\right)
\mu(\mathrm{d}a\mid s).
\end{equation}
The corresponding state-dependent soft Bellman operator
$\mathcal{T}:\mathcal{B}(\mathcal{S}\times\mathcal{A})
\to\mathcal{B}(\mathcal{S}\times\mathcal{A})$
is defined by
\begin{equation}
\label{eq:state-dependent-soft-bellman}
(\mathcal{T}f)(s, a)
\triangleq
r(s,a)
+
\gamma
\mathbb{E}_{s'\sim p(\cdot\mid s,a)}
\left[
    \mathcal{V}_{\beta}[f](s')
\right].
\end{equation}

Because $\mu(\cdot\mid s)$ is a probability measure, $|\mathcal V_\beta[f](s)|\le\|f\|_\infty$. Hence, $\mathcal T$ maps bounded functions to bounded functions and remains contractive under the supremum norm.

\begin{proposition}[Contraction of the state-dependent soft Bellman operator]
\label{prop-contraction-1}
Under the conditions above and $\gamma\in[0,1)$, for any
$f_1,f_2\in\mathcal{B}(\mathcal{S}\times\mathcal{A})$,
\begin{equation}
\|\mathcal{T}f_1-\mathcal{T}f_2\|_\infty
\leq
\gamma\|f_1-f_2\|_\infty.
\end{equation}
Consequently, $\mathcal{T}$ admits a unique fixed point
$Q_{\mathrm{soft}}^*$.
\end{proposition}

\begin{proof}
See Appendix~\ref{subsec:proof-prop-contraction-1}.
\end{proof}

We further analyze the Bellman operator under the location-shift decomposition. Consider the decomposition in Eq.~\ref{eq:q-soft}. Define the affine
shift operator
$\mathcal{S}_{\omega}:\mathcal{B}(\mathcal{S}\times\mathcal{A})
\to\mathcal{B}(\mathcal{S}\times\mathcal{A})$
by:
$
(\mathcal{S}_{\omega}f)(s, a)
\triangleq
f(s,a)+\omega\beta(s).
$
The Bellman operator associated with $\bar{Q}$ can then be written as:
$
\bar{\mathcal{T}}
\triangleq
\mathcal{S}_{-\omega}
\circ
\mathcal{T}
\circ
\mathcal{S}_{\omega}.
$
Expanding this definition yields
\begin{align}
(\bar{\mathcal{T}}f)(s, a)
\triangleq\;&
r(s,a)
+
\gamma
\mathbb{E}_{s'\sim p(\cdot\mid s,a)}
\left[
    \mathcal{V}_{\beta}[f](s')
\right]
+
\gamma\omega
\mathbb{E}_{s'\sim p(\cdot\mid s,a)}
\left[
    \beta(s')
\right]
-
\omega\beta(s).
\label{eq:shifted-soft-bellman}
\end{align}

The bounded temperature makes $\mathcal S_\omega$ an invertible translation on $\mathcal B(\mathcal S\times\mathcal A)$. Thus, $\bar{\mathcal T}$ maps this space to itself and inherits the same contraction modulus.

\begin{proposition}[Contraction and fixed-point correspondence]
\label{prop-contraction-2}
Under the same conditions, $\bar{\mathcal{T}}$ is a
$\gamma$-contraction on
$\bigl(\mathcal{B}(\mathcal{S}\times\mathcal{A}),\|\cdot\|_\infty\bigr)$.
Consequently, it admits a unique fixed point $\bar{Q}^*$.
\end{proposition}

\begin{proof}
See Appendix~\ref{subsec:proof-prop-contraction-2}.
\end{proof}
Therefore, the Bellman operator $\bar{\mathcal{T}}$ induced on the location parameter of the $Q$-function ensemble is well defined, enabling us to perform soft $Q$-learning directly with respect to this operator.

\subsection{Stochastic Bellman Target}
\label{sec:stochastic-target}
The ensemble maximum motivates an ideal Gumbel model for the extremal terms in a Bellman target. Lemma~\ref{lem:action-extremal-residual} gives the action-level limit. Lemma~\ref{lem:state-extremal-residual} describes a maximum over conditionally independent candidate residuals, and Lemma~\ref{lem:soft-value-target} identifies the conditional mean of the shared-residual value target. These identities specify the population quantities used to construct the finite-ensemble estimator.

For $K$ candidate actions $\{a'_j\}_{j=1}^K$ at $s'$, suppose the ideal action residuals are conditionally independent $\mathcal G(0,\beta(s'))$ variables. Define
\begin{equation}
    \label{eq:extremal-residual-state}
    g(s')\triangleq\max_{1\le j\le K}g(s',a'_j)-\beta(s')\log K.
\end{equation}
The subtraction removes the location shift from maximizing $K$ Gumbel variables, giving $g(s')\sim\mathcal G(0,\beta(s'))$ in this model. Its mean remains $\omega\beta(s')$.
The temporal difference has a Logistic distribution when the two extremal terms are independent and their scales match.

\begin{theorem}[Logistic Bellman target under the Gumbel model]
\label{thm:logistic-bellman-target}
Fix a bootstrapped transition $(s,a,s')$. Suppose $g(s,a)\sim\mathcal G(0,\beta(s))$ and $g(s')\sim\mathcal G(0,\beta(s'))$ are independent, with $\gamma\beta(s')=\beta(s)$. Then
\begin{equation}
    \label{eq:bellman-target}
    y(s,a)\triangleq r(s,a)+\gamma[\bar V(s')+g(s')]-g(s,a)
\end{equation}
satisfies, conditional on $(s,a,s')$,
\begin{equation}
    \label{eq:logistic-target}
    y(s,a)\overset d= r(s,a)+\gamma\bar V(s')+\mathcal L(0,\beta(s)).
\end{equation}
Its conditional mean and median are $r(s,a)+\gamma\bar V(s')$.
\end{theorem}
\begin{proof}
See Appendix~\ref{sec:proof-bellman-target}.
\end{proof}

For general scales, the Gumbel marginals give
$\mathbb E[y\mid s,a,s']=r+\gamma\bar V(s')+\omega[\gamma\beta(s')-\beta(s)]$.
Averaging over $s'$ recovers the location-shift operator in Eq.~\ref{eq:shifted-soft-bellman}. Appendix~\ref{sec:xcql-assumption-diagnostics} measures temporal scale ratios and the location and spread of the constructed finite-ensemble residuals.

\paragraph{From the asymptotic target to finite-ensemble estimates.}
We construct the estimator in three steps: estimate ensemble locations and scales, center the maximum over candidate residuals, and form a shared-residual value target. Median regression supplies a robust fit to this target, while squared regression fits the critic target. The population mean identity and the conditional regression objectives are detailed in Appendices~\ref{sec:proof-bellman-target} and~\ref{app:median-regression}.

A hat denotes a finite-sample statistic. Write $q_i(s,a)=Q_{\phi_i}(s,a)$ and $q_{[1]}(s,a)\le\cdots\le q_{[N]}(s,a )$ for its order statistics, so $M_N(s,a)=q_{[N]}(s,a)$. At $s'$, abbreviate $\widehat Q_j=\widehat Q(s',a'_j)$, $\widehat g_j=\widehat g(s',a'_j)$, and $\widehat\sigma_j^2=\widehat\sigma^2(s',a'_j)$. We use $N, K \ge 2$ and positive denominator scales; Table~\ref{tab:xcql_hyperparameters} lists the scale-smoothing settings.

\paragraph{Step 1: estimate the action-level location and residual.}
Under the Logistic parent model in Assumption~\ref{ass:dist}, the first two population L-moments equal the location and scale. Their sample estimates are
\begin{align}
    \widehat Q(s,a)&\triangleq\ell_{1,Q}(s,a)
    =\frac1N\sum_{i=1}^Nq_{[i]}(s,a),\label{eq:l-location}\\
    \widehat\beta(s,a)&\triangleq\ell_{2,Q}(s,a)
    =\frac{2}{N(N-1)}\sum_{i=1}^N(i-1)q_{[i]}(s,a)-\widehat Q(s,a).
    \label{eq:l-scale}
\end{align}
The population scale is state-conditioned, while its finite-ensemble estimates vary with the queried action. A positive predictor $\beta_\theta(s)$ fits these estimates across dataset actions. L-moments are linear in the order statistics and provide direct location-scale estimates; Appendix~\ref{app:l-moments} gives their distribution-specific maps.

The candidate residual uses the Logistic maximum's asymptotic location normalizer:
\begin{equation}
    \widehat g(s,a)\triangleq M_N(s,a)-\widehat Q(s,a)-\widehat\beta(s,a)\log N.
    \label{eq:g-hat}
\end{equation}
For the current dataset action in the critic target, the native estimator uses the amortized scale:
$\widetilde g_\theta(s,a)=M_N(s,a)-\widehat Q(s,a)-\beta_\theta(s)\log N$.
We use the empirical variance $\widehat\sigma^2(s,a)$ across the $N$ critic predictions, retaining action-dependent dispersion in the finite ensemble. Under independent heads, the population variance of the mean is $\sigma^2(s,a)/N$; Appendix~\ref{app:variance-deflation} gives the corresponding exponential-moment correction and covariance expression.

\paragraph{Step 2: center the residual after maximizing over candidate actions.}
For the $K$ candidate actions at $s'$, define
$\widehat{g}_{\max}(s')\triangleq\max_{1\leq j\leq K}\widehat{g}_j$ and let
$\widehat{g}_{[1]}\leq\cdots\leq\widehat{g}_{[K]}$ denote the ordered
candidate residuals. Their first two sample L-moments are
\begin{align}
    \ell_{1,g}(s')
    &=
    \frac{1}{K}\sum_{j=1}^{K}\widehat{g}_{[j]},
    \nonumber
    \quad\ell_{2,g}(s')
    =
    \frac{2}{K(K-1)}
    \sum_{j=1}^{K}(j-1)\widehat{g}_{[j]}
    -
    \ell_{1,g}(s'),
    \nonumber\\
    \widehat{\beta}_{g}(s')
    &\triangleq
    \frac{\ell_{2,g}(s')}{\log 2},
    \qquad
    \widehat{\mu}_{g}(s')
    \triangleq
    \ell_{1,g}(s')-\omega\widehat{\beta}_{g}(s').
    \label{eq:gumbel-l-scale}
\end{align}
Here, $\widehat{\mu}_{g}(s')$ and $\widehat{\beta}_{g}(s')$ fit a Gumbel location and scale to the candidate residuals. The Gumbel maximum location $\mu_g+\beta_g\log K$ motivates the plug-in centering
\begin{equation}
    \widehat{g}(s')
    \triangleq
    \widehat{g}_{\max}(s')
    -
    \Bigl[
        \widehat{\mu}_{g}(s')
        +
        \widehat{\beta}_{g}(s')\log K
    \Bigr].
    \label{eq:g-bias-corrected}
\end{equation}
The centered statistic enters the $Q$-target, while the uncentered maximum is subtracted in the shared-residual value target. The candidate scale $\widehat\beta_g(s')$ also sets the denominator of the native variance adjustment below. Appendix~\ref{app:gumbel-refinement} derives the location centering under the fitted Gumbel model.

\paragraph{Step 3: construct the shared-residual value target.}
For compactness, let $\bar{Q}_j\triangleq\bar{Q}(s',a'_j)$ and
$g_j\triangleq g(s',a'_j)$. The desired $K$-candidate approximation to
$\bar{V}(s')$ is
\begin{equation}
    \widetilde{V}_K(s')
    \triangleq
    \beta(s')
    \log
    \left[
        \frac{1}{K}
        \sum_{j=1}^{K}
        \exp\!\left(
            \frac{\bar{Q}_j}{\beta(s')}
        \right)
    \right].
    \label{eq:mc-soft-value-main}
\end{equation}
At the population level, the Gumbel-max identity suggests the
residual-canceling target
\begin{equation}
    Y_V^{\mathrm{pop}}(s')
    \triangleq
    \max_{1\leq j\leq K}
    \bigl\{\bar{Q}_j+g_j\bigr\}
    -
    \max_{1\leq j\leq K}g_j.
    \label{eq:value-target-main}
\end{equation}
For a fixed candidate set and independent common-scale Gumbel action residuals, Lemma~\ref{lem:soft-value-target} gives
$\mathbb E[Y_V^{\mathrm{pop}}\mid s',a'_{1:K}]=\widetilde V_K(s')$.
The shared construction therefore cancels the extremal mean offset and supplies the target for robust value regression. Appendix~\ref{app:median-regression} characterizes the conditional median fitted by the shared-target objective.

For a Gaussian location estimate $\widehat Q_j\sim\mathcal N(\bar Q_j,\sigma_j^2/N)$ and a fixed scale $\kappa>0$, subtracting $\sigma_j^2/(2N\kappa)$ from $\widehat Q_j$ exactly removes the noise-induced inflation of $\mathbb E[\exp(\widehat Q_j/\kappa)]$ (Appendix~\ref{app:variance-deflation}). This identity motivates the empirical variance adjustment
$\Delta_j^{\mathrm{loc}}(s')\triangleq\widehat\sigma_j^2/[2N\widehat\beta_g(s')]$.
The native estimator uses the candidate-residual Gumbel scale in this denominator and the empirical variance at each candidate. Larger measured variances receive larger deductions at a fixed state.

Combining residual cancellation with variance deflation gives the value target
used in the algorithm:
\begin{equation}
    y_V(s')
    =
    \max_{1\leq j\leq K}
    \left\{
        \widehat{Q}_j
        +
        \widehat{g}_j
        -
        \Delta_j^{\mathrm{loc}}(s')
    \right\}
    -
    \widehat{g}_{\max}(s').
    \label{eq:integrated-target}
\end{equation}
The shared maximum removes a common extremal contribution, and $\Delta_j^{\mathrm{loc}}$ adjusts the candidate scores using their measured dispersion. We train $V_\psi$ with median pinball loss, whose linear residual penalty provides a robust fit to $y_V$. Appendix~\ref{sec:xcql-assumption-diagnostics} reports the shared target's median discrepancy under controlled Gumbel residuals and the native transition residual's empirical calibration.

\paragraph{Critic target.}
Let $m\in\{0,1\}$ be the transition's bootstrap mask. The native critic target uses the centered successor residual and the amortized current-action residual:
\begin{equation}
    \label{eq:q-target}
    y_Q(s,a)\triangleq r(s,a)
    +\gamma m\bigl[V_\psi(s')+\widehat g(s')\bigr]
    -\widetilde g_\theta(s,a).
\end{equation}
Squared regression fits the conditional mean of this target. Under the ideal Gumbel marginals, the residual mean is $\omega[\gamma m\beta(s')-\beta(s)]$, retaining the location shift in Eq.~\ref{eq:sql-bar}. When $m=0$, the successor contribution vanishes. Theorem~\ref{thm:logistic-bellman-target} identifies the matched-scale, bootstrapped case; the finite estimator is assessed directly in Appendix~\ref{sec:xcql-assumption-diagnostics}.

\paragraph{Training objectives and target networks.}
For the regression objectives, let
$
    \rho_\tau(u)
    \triangleq
    u\bigl(\tau-\mathbf{1}\{u<0\}\bigr)
$
denote the pinball loss. At $\tau=1/2$,
$\rho_{1/2}(u)=\tfrac{1}{2}|u|$, so minimizing its conditional expectation
estimates a conditional median. The three learning objectives are therefore
\begin{align}
    \mathcal{L}_V(\psi)
    &\triangleq
    \mathbb{E}\!\left[
        \rho_{1/2}\!\left(y_V(s')-V_\psi(s')\right)
    \right],
    \label{eq:value-loss}
    \\
    \mathcal{L}_\beta(\theta)
    &\triangleq
    \mathbb{E}\!\left[
        \rho_{1/2}\!\left(
            \widehat{\beta}_{\phi}(s,a)-\beta_\theta(s)
        \right)
    \right],
    \label{eq:beta-loss}
    \\
    \mathcal{L}_Q(\phi)
    &\triangleq
    \frac{1}{N}
    \sum_{i=1}^{N}
    \mathbb{E}\!\left[
        \left(Q_{\phi_i}(s,a)-y_Q(s,a)\right)^2
    \right].
    \label{eq:critic-loss}
\end{align}
Here, $V_\psi$ fits the conditional median of $y_V$, $\beta_\theta$ fits the conditional median of the action-level L-scale over dataset pairs $(s, a)$, and each critic fits the conditional mean of $y_Q$. For resampled candidates, the expectation includes candidate randomness; with a fixed candidate cache, it is conditional on that cache. In implementation, all quantities
on the right-hand side of $y_V$ and $y_Q$ are treated as stop-gradient targets.
Slowly updated copies $(\phi^-,\psi^-)$ evaluate these targets; their
superscripts are implicit in Eqs.~\ref{eq:integrated-target}
and~\ref{eq:q-target} and explicit in the training procedure.
Algorithm~\ref{alg:deql-value} summarizes the complete value-learning phase
with these target networks.

\begin{algorithm}[t]
\caption{XCQL Value Learning}
\label{alg:deql-value}
\begin{algorithmic}[1]
\Require Offline dataset $\mathcal{D}$, behavior diffusion policy $\mu$, $N,K\ge2$, target-update rate $\tau$
\State Initialize critic ensemble $\phi$, value network $\psi$, and uncertainty network $\theta$
\State Initialize target copies $\phi^-\leftarrow\phi$ and $\psi^-\leftarrow\psi$
\For{each training iteration}
    \State Sample a minibatch $(s,a,r,s',m)\sim\mathcal{D}$ with bootstrap masks
    \State Sample or retrieve $K$ candidates $a'_1,\ldots,a'_K\sim\mu(\cdot\mid s')$
    \State Using $\phi^-$, compute the action-level statistics in Eqs.~\ref{eq:l-location}--\ref{eq:g-hat}
    \Statex \hspace{1.5em}for $(s,a)$ and for every successor candidate $(s',a'_j)$
    \State Compute $\widehat{g}_{\phi^-}(s')$ and $\widehat{g}_{\max,\phi^-}(s')$ using Eqs.~\ref{eq:gumbel-l-scale}--\ref{eq:g-bias-corrected}
    \For{$j=1,\ldots,K$}
        \State $\Delta_j^{\mathrm{loc}}\leftarrow
        \widehat{\sigma}_{j,\phi^-}^{2}/
        \bigl(2N\widehat{\beta}_{g,\phi^-}(s')\bigr)$
        \State $C_j\leftarrow
        \widehat{Q}_{j,\phi^-}+\widehat{g}_{j,\phi^-}-
        \Delta_j^{\mathrm{loc}}$
    \EndFor
    \State $y_V\leftarrow\max_j C_j-\widehat{g}_{\max,\phi^-}(s')$
    \State Update $\psi$ by descending $\rho_{1/2}\!\left(y_V-V_\psi(s')\right)$
    \State Update $\theta$ by descending
    $\rho_{1/2}\!\left(\widehat{\beta}_{\phi^-}(s,a)-\beta_\theta(s)\right)$
    \State $y_Q\leftarrow
    r+\gamma m\bigl[V_{\psi^-}(s')+\widehat{g}_{\phi^-}(s')\bigr]
    -\widetilde g_{\theta,\phi^-}(s,a)$
    \State Update every $Q_{\phi_i}$ by descending
    $\bigl(Q_{\phi_i}(s,a)-y_Q\bigr)^2$
    \State $\phi^-\leftarrow\tau\phi+(1-\tau)\phi^-$,
    $\psi^-\leftarrow\tau\psi+(1-\tau)\psi^-$
\EndFor
\end{algorithmic}
\end{algorithm}

\subsection{Policy Update via Contrastive Energy Prediction}
\label{sec:policy-update}
We combine Contrastive Energy Prediction (CEP) with the adjusted candidate values
to guide the frozen behavior diffusion policy $\mu(\cdot\mid s)$ in
Extreme-Value Calibrated Q-Learning (XCQL). Candidate sampling, Gaussian noising,
the contrastive objective, and score-guided reverse diffusion use the original
CEP formulation~\citep{lu2023contrastive}, with uncertainty-adaptive target
weights assigned to clean candidate actions. For $K$ candidates $\mathbf{a}^{(i)}\sim\mu(\cdot\mid s)$, define
\begin{align}
    C_i(s)
    &\triangleq
    \widehat{Q}(s,\mathbf{a}^{(i)})
    +
    \widehat{g}(s,\mathbf{a}^{(i)})
    -
    \frac{\widehat{\sigma}^{2}(s,\mathbf{a}^{(i)})}
         {2N\widehat{\beta}_g(s)},
    \label{eq:q-pess-policy}
    \\
    p_i^{\mathrm{XCQL}}(s)
    &\triangleq
    \frac{\exp\!\left(C_i(s)/\beta_\theta(s)\right)}
         {\sum_{j=1}^{K}\exp\!\left(C_j(s)/\beta_\theta(s)\right)}.
    \label{eq:deql-label}
\end{align}
At the current state, $\widehat\beta_g(s)$ is computed from the same $K$ candidate residuals using Eq.~\ref{eq:gumbel-l-scale}. Thus, $C_i(s)$ uses the value-backup adjustment, while $\beta_\theta(s)$ controls the sharpness of the CEP weights. Substituting Eq.~\ref{eq:g-hat} gives $C_i=M_{N,i}-\widehat\beta(s,a^{(i)})\log N-\Delta_i^{\mathrm{loc}}$. The action-dependent scale estimates and empirical variances determine the score adjustments; any component shared across candidates cancels in the softmax.

We use the uncertainty-adaptive soft energy labels
$p_i^{\mathrm{XCQL}}(s)$ with the original CEP contrastive training objective
and score-guided reverse-diffusion sampling procedure~\citep{lu2023contrastive}.
These labels translate the adjusted candidate values into relative action
preferences, with the state-dependent temperature controlling how strongly
the guidance favors the highest-valued candidates. During policy learning,
the critic ensemble, value network, uncertainty network, and behavior diffusion
model are frozen, and only the CEP guidance model is optimized to learn these
preferences across diffusion noise levels. At inference, the learned guidance
is inserted into the standard CEP reverse process to steer action generation
toward preferred candidates, so no critic evaluation is required along the
diffusion trajectory.

\begin{table*}[t]
\centering
\caption{\textbf{Performance comparison on the D4RL benchmarks.} 
We report D4RL scores under a diverse set of offline RL datasets. XCQL scores are reported as mean $\pm$ standard deviation over five random seeds.}
\label{tab:d4rl-main}
\resizebox{\textwidth}{!}{
\begin{tabular}{l|l|cccccc|c}
\toprule
\textbf{Environment} & \textbf{Dataset}
& \textbf{DPBC}
& \textbf{CQL}
& \textbf{IQL}
& \textbf{XQL}
& \textbf{QGPO}
& \textbf{QIPO}
& \textbf{XCQL (Ours)} \\
\midrule
\multirow{3}{*}{HalfCheetah}
& Med-Exp & 61.2 & 91.6 & 86.7 & 94.2 & 93.5 & 94.1 & \textbf{95.0$\pm$0.7} \\
& Med     & 42.5 & 44.0 & 47.4 & 48.3 & 54.1 & 48.2 & \textbf{58.2$\pm$0.5} \\
& Med-Rep & 30.4 & 45.5 & 44.2 & 45.2 & 47.6 & 45.3 & \textbf{53.7$\pm$0.5} \\
\midrule
\multirow{3}{*}{Hopper}
& Med-Exp & 62.8 & 105.4 & 91.5 & 111.2 & 108.0 & \textbf{112.1} & 111.2$\pm$0.7 \\
& Med     & 42.9 & 58.5 & 66.3 & 74.2 & 98.0 & 89.5 & \textbf{98.6$\pm$6.7} \\
& Med-Rep & 19.2 & 95.0 & 94.7 & 100.7 & 96.9 & 101.2 & \textbf{101.6$\pm$0.3} \\
\midrule
\multirow{3}{*}{Walker2d}
& Med-Exp & 84.8 & 108.8 & \textbf{112.7} & \textbf{112.7} & 110.7 & 110.1 & 110.4$\pm$0.5 \\
& Med     & 65.8 & 72.5 & 78.3 & 84.2 & 86.0 & 85.0 & \textbf{89.8$\pm$0.5} \\
& Med-Rep & 27.4 & 77.2 & 73.9 & 82.2 & 84.4 & 90.1 & \textbf{93.9$\pm$1.1} \\
\midrule
\multirow{4}{*}{AntMaze}
& Umaze & 66.7 & 94.8 & 87.5 & 96.2 & 96.4 & 97.5 & \textbf{98.3$\pm$2.2} \\
& Umaze-Diverse & 58.3 & 53.8 & 62.2 & 72.5 & 74.4 & 73.9 & \textbf{75.0$\pm$6.4} \\
& Med-Play     & 4.5 & 80.5 & 71.2 & 80.7 & 83.6 & 82.8 & \textbf{85.0$\pm$5.4} \\
& Med-Diverse & 3.7 & 71.0 & 70.0 & 77.2 & 83.8 & \textbf{86.0} & {73.3$\pm$6.8} \\
\bottomrule
\end{tabular}
}
\end{table*}

\section{Experiments}

For the empirical analysis and validation to our proposed algorithm and theoretical derivations, we evaluate XCQL on diverse offline RL tasks and datasets against existing baselines, describing the setup in Section~\ref{sec:exp-setup}, standard and diffusion-based comparisons in Section~\ref{sec:main-results}, comparisons with baselines containing critic-ensembles in Section~\ref{sec:ensemble}, ablation studies in Section~\ref{sec:ablation} and Appendix~\ref{sec:additional-ablation}. Additionally, we assess the modeling assumptions for our theoretical derivations in Appendix~\ref{sec:xcql-assumption-diagnostics}.
\subsection{Experimental Setup}
\label{sec:exp-setup}

\paragraph{Environments and Datasets.}
We evaluate on D4RL~\citep{fu2020d4rl}, a standard offline RL benchmark, using HalfCheetah, Hopper, and Walker2d with medium-expert, medium, and medium-replay datasets. To assess long-horizon decision-making, we use AntMaze mazes of increasing difficulty (Umaze and Medium) with play and diverse datasets, which differ in their data-collection distributions of starting and goal locations.

\paragraph{Baseline Methods.} We compare against three categories: standard offline RL methods IQL \citep{kostrikov2021offline}, CQL \citep{kumar2020conservative}, and XQL \citep{garg2023extreme}; diffusion-based methods QGPO \citep{lu2023contrastive} and QIPO \citep{zhang2025energy}, plus diffusion-policy behavior cloning \citep{chi2025diffusion}; and critic-ensemble methods SAC-N and EDAC \citep{an2021uncertainty}. We also construct Ens-QGPO, which subtracts the ensemble standard deviation from its mean and uses this pessimistic estimate in the standard QGPO policy update.

\subsection{Main Results}
\label{sec:main-results}
\begin{wrapfigure}{r}{0.45\linewidth}
    \centering
    \vspace{-0.5em}
    \includegraphics[width=\linewidth]{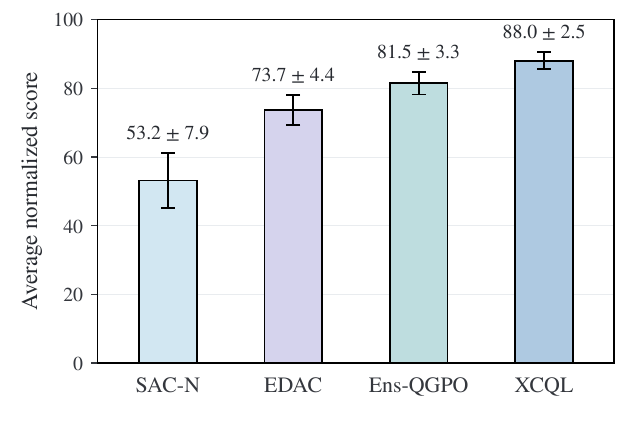}
    \caption{\textbf{Results on Baselines with Critic Ensembles.} We report the mean and standard deviation across five seeds of scores averaged over 9 locomotion and 4 AntMaze datasets. XCQL achieves the highest mean score among the compared methods.}
    \label{fig:ensemble}
    \vspace{-2.2em}
\end{wrapfigure}
\paragraph{Results on Standard Offline RL and Diffusion-Based Baselines.}
Table~\ref{tab:d4rl-main} compares XCQL with standard offline RL methods (CQL, IQL, and XQL) and diffusion-based baselines (DPBC, QGPO, and QIPO) across 13 D4RL tasks. Overall, XCQL achieves the highest reported mean on 10 out of 13 tasks, with an average normalized score of \textbf{88.0}, outperforming the strongest baseline, QGPO (86.0), by 2.0 points, and QIPO (85.8) and XQL (83.0) by 2.2 and 5.0 points, respectively. On the nine MuJoCo locomotion tasks, XCQL achieves an average score of \textbf{90.3}, exceeding QGPO (86.6) by 3.7 points, with particularly notable improvements on HalfCheetah-Medium (+4.1) and HalfCheetah-Medium-Replay (+6.1). On AntMaze, XCQL achieves the highest reported means on three of four tasks, and QIPO achieves the highest score on the Medium-Diverse task.

\paragraph{Results on Baselines with Critic Ensembles.}
\label{sec:ensemble}
We compare XCQL with SAC-N \citep{an2021uncertainty}, EDAC \citep{an2021uncertainty}, and Ens-QGPO (QGPO \citep{lu2023contrastive} with pessimistic critic ensembles), using $N=10$ critics for all methods. Following Table~\ref{tab:d4rl-main}, we report the mean and standard deviation over five random seeds of scores averaged across all 13 D4RL datasets (9 locomotion and 4 AntMaze). Figure~\ref{fig:ensemble} shows that XCQL ($88.0\pm2.5$) achieves a higher mean score than the strongest ensemble baseline, Ens-QGPO ($81.5\pm3.3$). These results compare the complete methods with the same number of critics; the component studies below examine the effects of temperature adaptation and target construction.

\begin{table*}[t]
\centering
\caption{\textbf{XCQL ablation studies.}
Left: fixed versus adaptive scale settings for value learning and CEP
guidance on Walker2d-medium-replay. The affected scale quantities and
fixed values are specified in Appendix~\ref{sec:additional-ablation}.
Right: ablations of calibration components on HalfCheetah-medium-replay.
We report the mean $\pm$ standard deviation of D4RL normalized scores
over five random seeds. \textbf{Bold} indicates the highest mean in
each study.}
\label{tab:xcql_ablations}
\small
\renewcommand{\arraystretch}{1.12}

\begin{minipage}[t]{0.47\textwidth}
    \centering
    \textbf{(a) Temperature adaptation}
    \vspace{0.5em}

    \begin{tabular}{ccr}
        \toprule
       \textbf{Value learning} & \textbf{CEP guidance} & \textbf{Score}\\
        \midrule
        Fixed    & Fixed    & 74.7$\pm$4.4 \\
        Fixed    & Adaptive & 64.2$\pm$5.8 \\
        Adaptive & Fixed    & 87.5$\pm$3.2 \\
        Adaptive & Adaptive & \textbf{93.9$\pm$1.1} \\
        \bottomrule
    \end{tabular}
\end{minipage}
\hfill
\begin{minipage}[t]{0.49\textwidth}
    \centering
    \textbf{(b) Calibration components}
    \vspace{0.5em}

    \begin{tabular}{lr}
        \toprule
        \textbf{Variant} & \textbf{Score} \\
        \midrule
        Full XCQL & \textbf{53.7$\pm$0.5} \\
        Without $\Delta_j^{\mathrm{loc}}$ & 51.6$\pm$0.3 \\
        Without $\widehat{\beta}_g(s')\log K$ & 52.8$\pm$0.6 \\
        Conventional moments & 50.5$\pm$1.3 \\
        \bottomrule
    \end{tabular}
\end{minipage}
\end{table*}

\subsection{Ablation Studies}
\label{sec:ablation}
Table~\ref{tab:xcql_ablations} examines temperature adaptation and the contributions of individual calibration components. On Walker2d-medium-replay-v2, adapting only the value-backup temperature improves the score from $74.7\pm4.4$ to $87.5\pm3.2$, while adapting only the CEP temperature reduces it to $64.2\pm5.8$. Enabling adaptation in both components achieves the highest score of $93.9\pm1.1$, indicating that adaptive CEP guidance benefits from being paired with uncertainty-adaptive value learning. On HalfCheetah-medium-replay-v2, removing the variance correction $\Delta_j^{\mathrm{loc}}$ decreases the score from $53.7\pm0.5$ to $51.6\pm0.3$, while removing the finite-$K$ centering term $\widehat{\beta}_g(s')\log K$ yields $52.8\pm0.6$. Replacing L-moments with conventional moment estimators further reduces performance to $50.5\pm1.3$. On these two datasets, the results support joint temperature adaptation and show gains from the variance adjustment, residual centering, and L-moment estimation in the complete method.

\section{Conclusion and Future Work}

In this work, we proposed an uncertainty-adaptive soft $Q$-learning framework for diffusion-based offline RL. A Logistic ensemble model connects critic dispersion with Gumbel extrema and motivates state-dependent temperatures for a behavior-relative soft Bellman operator. This yields sharper candidate weighting where critics agree and softer aggregation where their predictions are more dispersed. We established contraction for fixed temperature functions and used the associated target identities to construct a finite-ensemble estimator with L-moments, residual centering, robust value regression, and variance adjustment. The same candidate statistics inform diffusion-policy guidance through CEP, allowing the learned action preferences to reflect both estimated value and ensemble uncertainty while retaining the standard CEP training and sampling procedure. Experiments on D4RL demonstrated competitive or superior mean performance against strong offline RL baselines, while targeted ablations and residual diagnostics characterized the effects of temperature adaptation and the estimator's calibration components. Future work will investigate the joint dynamics of value and temperature learning and develop finite-ensemble error bounds that account for dependence among critics. We will also explore uncertainty-adaptive calibration for offline-to-online learning, where additional interactions can refine value estimates and diffusion-policy guidance.

\bibliography{main}
\bibliographystyle{tmlr}
\clearpage
\appendix

\section{Hyperparameters and Implementation Details}
Table~\ref{tab:xcql_hyperparameters} summarizes the hyperparameter settings, neural network architectures, and policy parameterizations used in XCQL. For locomotion tasks, we set the guidance scale to $w_{\mathrm{cg}}=1.0$ for medium-expert datasets and $w_{\mathrm{cg}}=6.0$ for medium and medium-replay datasets.
\begin{table}[H]
\centering
\caption{Hyperparameters and architectural details of XCQL.}
\label{tab:xcql_hyperparameters}
\small
\setlength{\tabcolsep}{8pt}
\begin{tabular}{lcc}
\toprule
Hyperparameter & Locomotion & AntMaze \\
\midrule
\multicolumn{3}{l}{\textbf{Algorithm}} \\
Discount factor $\gamma$ & $0.99$ & $0.99$ \\
Number of critics $N$ & $10$ & $10$ \\
Action candidates per state $K$ & $16$ & $32$ \\
Value/scale regression quantile & $0.5$ & $0.5$ \\
Target-network update rate $\tau$ & $0.005$ & $0.005$ \\
Squareplus smoothing constant $c$ & $10^{-2}$ & $10^{-4}$ \\
\midrule
\multicolumn{3}{l}{\textbf{Network architecture}} \\
Diffusion backbone & U-Net & U-Net \\
Diffusion hidden widths & $(512,256,128)$ & $(512,256,128)$ \\
Condition/time embedding dimension & $64$ & $64$ \\
Critic hidden widths & $(256,256)$ & $(256,256,256)$ \\
Value/scale network hidden widths & $(256,256)$ & $(256,256)$ \\
CEP network hidden widths & $(256,256,256)$ & $(256,256,256)$ \\
\midrule
\multicolumn{3}{l}{\textbf{Optimization}} \\
BC optimizer & AdamW & AdamW \\
BC learning rate & $2\times10^{-4}$ & $10^{-4}$ \\
BC weight decay & $10^{-5}$ & $10^{-5}$ \\
Q/value/scale optimizer & Adam & Adam \\
Q/value/scale learning rate & $3\times10^{-4}$ & $3\times10^{-4}$ \\
CEP optimizer & Adam & Adam \\
CEP learning rate & $10^{-3}$ & $3\times10^{-4}$ \\
BC batch size & $256$ & $4096$ \\
Q/CEP batch size & $256$ & $256$ \\
Diffusion/CEP EMA decay & $0.9999$ & $0.9999$ \\
BC gradient updates & $10^{6}$ & $6\times10^{5}$ \\
Q gradient updates & $5\times10^{5}$ & $10^{6}$ \\
CEP gradient updates & $2\times10^{5}$ & $10^{6}$ \\
\midrule
\multicolumn{3}{l}{\textbf{Diffusion and action sampling}} \\
Noise schedule & Cosine & Cosine \\
Prediction target & Noise $\epsilon$ & Noise $\epsilon$ \\
Sampling solver & DDPM & DPM-Solver++ (2M) \\
Denoising steps for support collection & $10$ & $30$ \\
Denoising steps for policy execution & $5$ & $30$ \\
Classifier guidance scale $w_{\mathrm{cg}}$ & $\{1.0,6.0\}$ & $3.0$\\
\bottomrule
\end{tabular}
\end{table}
\section{Proofs and Supporting Results}

This appendix establishes the fixed-temperature operator results and the
distributional identities used to construct the estimator. Operator statements
use the bounded rewards, measurable probability kernels, and fixed positive
bounded temperature specified in Section~\ref{sec:soft-backup}. Residual
identities are conditional on the stated transition and candidate actions.

\subsection{Proof of Proposition~\ref{prop-contraction-1}}
\label{subsec:proof-prop-contraction-1}
\begin{proof}
Let $f\in\mathcal{B}(\mathcal{S}\times\mathcal{A})$. Since
$\mu(\cdot\mid s)$ is a probability measure,
\begin{equation}
    e^{-\|f\|_\infty/\beta(s)}
    \leq
    \int_{\mathcal A}e^{f(s,a)/\beta(s)}\,\mu(\mathrm{d}a\mid s)
    \leq
    e^{\|f\|_\infty/\beta(s)}.
\end{equation}
Thus, $|\mathcal V_\beta[f](s)|\leq\|f\|_\infty$ and
$\|\mathcal Tf\|_\infty\leq\|r\|_\infty+\gamma\|f\|_\infty$.
The kernel assumptions give measurability, so $\mathcal T$ maps
$\mathcal B(\mathcal S\times\mathcal A)$ into itself.

For $f_1,f_2\in\mathcal B(\mathcal S\times\mathcal A)$, set
$\delta=\|f_1-f_2\|_\infty$. The pointwise bounds
$f_2(s,a)-\delta\leq f_1(s,a)\leq f_2(s,a)+\delta$ imply
\begin{align}
    e^{-\delta/\beta(s)}
    \int_{\mathcal A}e^{f_2(s,a)/\beta(s)}\,\mu(\mathrm{d}a\mid s)
    &\leq
    \int_{\mathcal A}e^{f_1(s,a)/\beta(s)}\,\mu(\mathrm{d}a\mid s)
    \nonumber\\
    &\leq
    e^{\delta/\beta(s)}
    \int_{\mathcal A}e^{f_2(s,a)/\beta(s)}\,\mu(\mathrm{d}a\mid s).
\end{align}
Taking logarithms and multiplying by $\beta(s)$ gives
\begin{equation}
    |\mathcal V_\beta[f_1](s)-\mathcal V_\beta[f_2](s)|
    \leq\delta.
    \label{eq:soft-value-lipschitz}
\end{equation}
Consequently,
\begin{align}
    |(\mathcal Tf_1)(s,a)-(\mathcal Tf_2)(s,a)|
    &\leq\gamma\mathbb E_{s'\sim p(\cdot\mid s,a)}
    |\mathcal V_\beta[f_1](s')-\mathcal V_\beta[f_2](s')|
    \nonumber\\
    &\leq\gamma\delta.
\end{align}
Taking the supremum proves the contraction inequality. The space is complete
and $\gamma<1$, so the Banach fixed-point theorem gives a unique
$Q_{\mathrm{soft}}^*\in\mathcal B(\mathcal S\times\mathcal A)$.
\end{proof}

\subsection{Proof of Proposition~\ref{prop-contraction-2}}
\label{subsec:proof-prop-contraction-2}
\begin{proof}
Boundedness of $\beta$ makes
$\mathcal S_\omega f=f+\omega\beta$ a bijective isometry of
$\mathcal B(\mathcal S\times\mathcal A)$, with inverse
$\mathcal S_{-\omega}$. Hence
$\bar{\mathcal T}=\mathcal S_{-\omega}\circ\mathcal T\circ
\mathcal S_\omega$ maps this space into itself. Moreover,
\begin{align}
    \|\bar{\mathcal T}f_1-\bar{\mathcal T}f_2\|_\infty
    &=\|\mathcal T(\mathcal S_\omega f_1)
        -\mathcal T(\mathcal S_\omega f_2)\|_\infty
    \\
    &\leq\gamma\|\mathcal S_\omega f_1-\mathcal S_\omega f_2\|_\infty
    =\gamma\|f_1-f_2\|_\infty.
\end{align}
The Banach fixed-point theorem therefore gives a unique fixed point.
Applying the conjugacy to $\mathcal TQ_{\mathrm{soft}}^*=Q_{\mathrm{soft}}^*$
identifies it as
$\bar Q^*=\mathcal S_{-\omega}Q_{\mathrm{soft}}^*$.
\end{proof}

\subsection{Proof of Lemma~\ref{lemma:gumbel-softmax}}
\label{subsec:proof-lemma-1}
\begin{proof}
Let $M=\max_{1\leq j\leq K}\{\alpha_j+g_j\}$. Independence gives
\begin{align}
    \mathbb P(M\leq x)
    &=\prod_{j=1}^K\mathbb P(g_j\leq x-\alpha_j)
    \\
    &=\prod_{j=1}^K
      \exp\!\left[-\exp\!\left(-\frac{x-\alpha_j}{\beta}\right)\right]
    \\
    &=\exp\!\left[-e^{-x/\beta}\sum_{j=1}^K e^{\alpha_j/\beta}\right]
    \\
    &=\exp\!\left[-\exp\!\left(
      -\frac{x-\beta\log\sum_{j=1}^K e^{\alpha_j/\beta}}{\beta}
      \right)\right].
\end{align}
This is the CDF of a Gumbel variable with location
$\beta\log\sum_{j=1}^K e^{\alpha_j/\beta}$ and scale $\beta$.
\end{proof}

\subsection{Proof of Lemma~\ref{lem:ensemble-maxima}}
\label{subsec:proof-ensemble-maxima}
\begin{proof}
Fix $(s,a)$ and abbreviate $\bar q=\bar Q(s,a)$ and $b=\beta(s)$.
Under Assumption~\ref{ass:dist}, the CDF of one critic prediction is
$F(q)=[1+\exp(-(q-\bar q)/b)]^{-1}$. Therefore,
\begin{equation}
    \mathbb P\!\left(M_N-\bar q-b\log N\leq x\right)
    =\left(1+\frac{e^{-x/b}}{N}\right)^{-N}
    \longrightarrow\exp(-e^{-x/b}).
\end{equation}
This proves the stated Gumbel limit.

For the mean, represent the predictions as
$q_i=\bar q+b\log(U_i/(1-U_i))$ with iid
$U_i\sim\operatorname{Unif}(0,1)$. Then $U_{(N)}=\max_iU_i$ has density
$Nu^{N-1}$ on $(0,1)$. Writing $H_n=\sum_{k=1}^n k^{-1}$ and $H_0=0$,
\begin{equation}
    \mathbb E[\log U_{(N)}]=-\frac1N,
    \qquad
    \mathbb E[-\log(1-U_{(N)})]=H_N.
\end{equation}
It follows that
\begin{equation}
    \mathbb E[M_N]-\bar q
    =b\left(H_N-\frac1N\right)
    =bH_{N-1}
    =b(\log N+\omega)+o(1).
\end{equation}
The exact formula supplies the first-moment limit along with distributional
convergence.
\end{proof}

\subsection{Proof of Theorem~\ref{thm:logistic-bellman-target}}
\label{sec:proof-bellman-target}

We first distinguish the finite-ensemble residual from its limiting Gumbel
model, then give the state-level and soft-value identities in that model.

\subsubsection{Action-level residual}

\begin{lemma}[Action-level extremal residual]
\label{lem:action-extremal-residual}
Under Assumption~\ref{ass:dist}, define
\begin{equation}
    g_N(s,a)=M_N(s,a)-\beta(s)\log N-\bar Q(s,a).
    \label{eq:extremal-residual}
\end{equation}
Then
\begin{equation}
    g_N(s,a)\xrightarrow{d}\mathcal G(0,\beta(s)),
    \qquad
    \mathbb E[g_N(s,a)]
    =\beta(s)(H_{N-1}-\log N)\longrightarrow\omega\beta(s).
\end{equation}
\end{lemma}

\begin{proof}
Both statements follow from Lemma~\ref{lem:ensemble-maxima} after subtracting
the deterministic location and the normalizer $\beta(s)\log N$.
\end{proof}

In the following identities, $g(s,a)\sim\mathcal G(0,\beta(s))$ denotes
the ideal limiting residual. A zero Gumbel location corresponds to mean
$\omega\beta(s)$ and median $-\beta(s)\log\log2$.

\subsubsection{State-level residual}

\begin{lemma}[State-level extremal residual]
\label{lem:state-extremal-residual}
Fix $s'$ and candidate actions $a'_1,\ldots,a'_K$. Suppose that, conditional
on these quantities, the residuals $g_j=g(s',a'_j)$ are independent
$\mathcal G(0,\beta(s'))$ variables. Set
\begin{equation}
    b_K(s')=\beta(s')\log K,
    \qquad
    g(s')=\max_{1\leq j\leq K}g_j-b_K(s').
    \label{eq:state-residual}
\end{equation}
Then $g(s')\sim\mathcal G(0,\beta(s'))$.
\end{lemma}

\begin{proof}
Apply Lemma~\ref{lemma:gumbel-softmax} with $\alpha_j=0$ for all $j$:
\begin{equation}
    \max_jg_j\overset{d}{=}\beta(s')\log K+g_0,
    \qquad g_0\sim\mathcal G(0,\beta(s')).
\end{equation}
Subtracting $b_K(s')$ gives the result.
\end{proof}

\subsubsection{Soft-value residual}

\begin{lemma}[Shared and independent-copy soft-value targets]
\label{lem:soft-value-target}
Fix $s'$ and candidate actions $a'_1,\ldots,a'_K$. Write
$q_j=\bar Q(s',a'_j)$, $b=\beta(s')$, and define
\begin{equation}
    \widetilde V_K(s')=b\log\left[\frac1K\sum_{j=1}^K e^{q_j/b}\right].
    \label{eq:mc-soft-value}
\end{equation}
Let $g_1,\ldots,g_K$ and $g'_1,\ldots,g'_K$ be mutually independent
$\mathcal G(0,b)$ variables. The first maximum satisfies
\begin{equation}
    \max_j(q_j+g_j)-b\log K
    \overset{d}{=}\widetilde V_K(s')+g_V,
    \qquad g_V\sim\mathcal G(0,b).
    \label{eq:gumbel-soft-value}
\end{equation}
For the shared-residual target
\begin{equation}
    Y_V(s')=\max_j(q_j+g_j)-\max_jg_j,
    \label{eq:value-target}
\end{equation}
the conditional mean is
\begin{equation}
    \mathbb E[Y_V(s')\mid s',a'_{1:K}]=\widetilde V_K(s').
    \label{eq:shared-value-mean}
\end{equation}
The independent-copy target
$Y_V^{\mathrm{ind}}(s')=\max_j(q_j+g_j)-\max_jg'_j$ satisfies
\begin{equation}
    Y_V^{\mathrm{ind}}(s')\mid(s',a'_{1:K})
    \overset{d}{=}\widetilde V_K(s')+\mathcal L(0,b).
    \label{eq:value-target-logistic}
\end{equation}
Its conditional mean and median both equal $\widetilde V_K(s')$.
\end{lemma}

\begin{proof}
Lemma~\ref{lemma:gumbel-softmax} gives the first maximum a Gumbel law with
location $b\log\sum_j e^{q_j/b}=b\log K+\widetilde V_K(s')$ and scale $b$.
The second maximum has location $b\log K$ and the same scale. Consequently,
\begin{align}
    \mathbb E[Y_V(s')\mid s',a'_{1:K}]
    &=\left[b\log K+\widetilde V_K(s')+\omega b\right]
      -\left[b\log K+\omega b\right]
    \nonumber\\
    &=\widetilde V_K(s').
\end{align}
This mean calculation uses the two marginal expectations and holds with the
shared residuals. In $Y_V^{\mathrm{ind}}$, the two maxima are independent.
After their location shifts cancel, their difference is the difference of
two independent $\mathcal G(0,b)$ variables, which has law
$\mathcal L(0,b)$.
\end{proof}

\subsubsection{Main proof}

\begin{proof}[Proof of Theorem~\ref{thm:logistic-bellman-target}]
Condition on the bootstrapped transition $(s,a,s')$. Under the theorem's ideal residual model,
$g(s,a)\sim\mathcal G(0,\beta(s))$ and
$g(s')\sim\mathcal G(0,\beta(s'))$ are independent. Positive scaling gives

\begin{equation}
    \gamma g(s')\sim\mathcal G(0,\gamma\beta(s'))
    =\mathcal G(0,\beta(s))
\end{equation}
under $\gamma\beta(s')=\beta(s)$. For independent standard exponential
variables $E_1,E_2$, write two such Gumbels as $-\beta(s)\log E_1$ and
$-\beta(s)\log E_2$. Their difference has CDF
\begin{equation}
    \mathbb P\!\left(\beta(s)\log\frac{E_2}{E_1}\leq x\right)
    =\frac{1}{1+e^{-x/\beta(s)}}.
\end{equation}
Thus, $\gamma g(s')-g(s,a)\sim\mathcal L(0,\beta(s))$. Substitution into
Eq.~\ref{eq:bellman-target} proves Eq.~\ref{eq:logistic-target}. Symmetry
gives the stated conditional mean and median.
\end{proof}

For arbitrary scales, the same marginal means give
\begin{equation}
    \mathbb E[y(s,a)\mid s,a,s']
    =r(s,a)+\gamma\bar V(s')
      +\omega\bigl[\gamma\beta(s')-\beta(s)\bigr].
    \label{eq:target-mean-shift}
\end{equation}
Averaging over $s'$ recovers the shifted Bellman operator in
Eq.~\ref{eq:shifted-soft-bellman}. This identity uses marginal means, allowing
dependence between the current and successor residuals. With bootstrap mask
$m$, the conditional formula uses $\gamma m$ in place of $\gamma$; at $m=0$
the residual is $-g(s,a)$ with mean $-\omega\beta(s)$.

\section{Finite-$K$ Centering of the State-Level Residual}
\label{app:gumbel-refinement}

At a successor state $s'$, let
$\widehat g_{[1]}(s')\leq\cdots\leq\widehat g_{[K]}(s')$ be the ordered
action-level residuals computed from the critic ensemble. For $K\geq2$, their
first two sample L-moments are
\begin{align}
    \ell_{1,g}(s')&=\frac1K\sum_{j=1}^K\widehat g_{[j]}(s'),
    \\
    \ell_{2,g}(s')&=\frac{2}{K(K-1)}
      \sum_{j=1}^K(j-1)\widehat g_{[j]}(s')-\ell_{1,g}(s').
\end{align}
For $G\sim\mathcal G(\mu_g,\beta_g)$, the population L-moments are
$\lambda_1=\mu_g+\omega\beta_g$ and $\lambda_2=\beta_g\log2$. The
corresponding parameter estimates are
\begin{equation}
    \widehat\beta_g(s')=\frac{\ell_{2,g}(s')}{\log2},
    \qquad
    \widehat\mu_g(s')=\ell_{1,g}(s')-\omega\widehat\beta_g(s').
    \label{eq:gumbel-parameter-map}
\end{equation}
For independent draws with known parameters, the maximum has location
$\mu_g+\beta_g\log K$ and scale $\beta_g$. Substituting the fitted
parameters yields the empirical statistic
\begin{equation}
    \widehat g(s')=\widehat g_{\max}(s')
       -\left[\widehat\mu_g(s')+\widehat\beta_g(s')\log K\right],
\end{equation}
as in Eq.~\ref{eq:g-bias-corrected}. The fitted location accommodates a
nonzero location in the observed candidate residuals. The resulting
finite-sample law includes the effects of fitting the parameters and taking
the maximum on the same residual sample; Appendix~\ref{sec:xcql-assumption-diagnostics}
reports its empirical calibration.

The critic L-scale $\widehat\beta(s',a'_j)$ measures dispersion across heads
at a queried action. The Gumbel scale $\widehat\beta_g(s')$ measures
dispersion across the resulting candidate residuals. XCQL uses the latter in
the finite-candidate centering and the native variance correction. The same
construction is applied to the current-state candidate pool for CEP labels.

\section{Variance Deflation for Noisy Location Estimates}
\label{app:variance-deflation}

For independent critic predictions with finite variance, the central limit
approximation for their sample mean is
\begin{equation}
    \widehat Q_j\approx
    \mathcal N\!\left(\bar Q_j,\frac{\sigma_j^2}{N}\right).
    \label{eq:q-location-normal}
\end{equation}
The Logistic parent model gives $\sigma_j^2=\pi^2\beta^2(s')/3$.
The native estimator uses the empirical variance across critic heads,
allowing its fitted value to vary across candidate actions. The following
identity describes the effect of Gaussian location noise before taking a
logarithm or a maximum.

\begin{proposition}[Exponential-space inflation under Gaussian location noise]
\label{prop:variance-deflation}
Let each $X_j$ have marginal distribution
$\mathcal N(\mu_j,\varsigma_j^2)$ for $j=1,\ldots,K$, and let
deterministic weights $w_j>0$ satisfy $\sum_jw_j=1$. Then
\begin{equation}
    \mathbb E\!\left[\sum_{j=1}^K w_je^{X_j}\right]
    =\sum_{j=1}^K w_j
       \exp\!\left(\mu_j+\frac12\varsigma_j^2\right).
    \label{eq:exp-mixture}
\end{equation}
Consequently,
\begin{equation}
    \log\mathbb E\!\left[\sum_{j=1}^K w_je^{X_j}\right]
       -\log\sum_{j=1}^K w_je^{\mu_j}
    =\log\!\left(
        \frac{\sum_{j=1}^K w_je^{\mu_j+\varsigma_j^2/2}}
             {\sum_{j=1}^K w_je^{\mu_j}}
       \right).
    \label{eq:hetero-bias}
\end{equation}
\end{proposition}

\begin{proof}
The Gaussian exponential-moment identity gives
$\mathbb E[e^{X_j}]=e^{\mu_j+\varsigma_j^2/2}$ for every $j$.
Linearity of expectation gives Eq.~\ref{eq:exp-mixture}, including when the
$X_j$ are dependent. Taking logarithms and subtracting the noise-free log
mixture gives Eq.~\ref{eq:hetero-bias}.
\end{proof}

For a fixed temperature $\kappa>0$, let
$\widehat Q_j\sim\mathcal N(\bar Q_j,\tau_j^2)$. Applying the proposition
to $X_j=\widehat Q_j/\kappa$ gives
\begin{equation}
    \mathbb E\!\left[
      \exp\!\left(\frac{\widehat Q_j-\tau_j^2/(2\kappa)}{\kappa}\right)
      \right]
    =\exp\!\left(\frac{\bar Q_j}{\kappa}\right).
    \label{eq:fixed-temperature-variance-correction}
\end{equation}
Under the independent-head approximation, $\tau_j^2=\sigma_j^2/N$.
The native score substitutes the empirical head variance and the fitted
candidate-residual scale:
\begin{equation}
    \Delta_j^{\mathrm{loc}}(s')
    =\frac{\widehat\sigma_j^2}{2N\widehat\beta_g(s')}.
\end{equation}
This gives an action-dependent penalty when the empirical head variances
differ. The fixed-temperature identity concerns the exponential first moment
at the same $\kappa$ used in the correction. XCQL applies its fitted score
inside a shared-residual maximum and CEP labels with temperature
$\beta_\theta$; these objectives are specified in the main text and assessed
by the component ablations.

With dependent critic heads, the variance of their average is
\begin{equation}
    \operatorname{Var}(\widehat Q_j)
    =\frac{1}{N^2}\sum_{i,k=1}^N
      \operatorname{Cov}(Q_i(s',a'_j),Q_k(s',a'_j)).
    \label{eq:ensemble-mean-covariance}
\end{equation}
For exchangeable heads with marginal variance $\sigma_j^2$ and pairwise
correlation $\rho_j$, this becomes
$\sigma_j^2[1+(N-1)\rho_j]/N$. The native proxy
$\widehat\sigma_j^2/N$ corresponds to the independent-head model, while
the covariance expression specifies the effect of shared training noise.

\section{L-Moment Estimation for Logistic and Gumbel Models}
\label{app:l-moments}

L-moments are linear functionals of a distribution's quantile function and
can be estimated from order statistics~\citep{hosking1990lmoments}. XCQL uses
the first two L-moments to fit the locations and scales of its two residual
models.

\subsection{Population L-Moments}

Let $X$ have finite first moment and quantile function
$Q_X(u)=F_X^{-1}(u)$. Its first two population L-moments are
\begin{align}
    \lambda_1&=\int_0^1Q_X(u)\,\mathrm du=\mathbb E[X],
    \\
    \lambda_2&=\int_0^1Q_X(u)(2u-1)\,\mathrm du
       =\frac12\mathbb E[X_{(2:2)}-X_{(1:2)}],
\end{align}
where the order statistics are formed from two independent copies of $X$.
The first L-moment gives the mean, and the second measures dispersion through
pairwise order-statistic differences.

\subsection{Sample Estimators}

For $m\geq2$ iid observations with finite first moment, ordered as
$X_{[1]}\leq\cdots\leq X_{[m]}$, unbiased sample estimators are
\begin{align}
    \ell_1&=\frac1m\sum_{i=1}^mX_{[i]},
    \label{eq:l1}
    \\
    \ell_2&=\frac{2}{m(m-1)}
      \sum_{i=1}^m(i-1)X_{[i]}-\ell_1.
    \label{eq:l2}
\end{align}
Equation~\ref{eq:l-location} applies these statistics to critic outputs, and
Eq.~\ref{eq:gumbel-l-scale} applies them to candidate residuals. The
distributional interpretation of each statistic follows the corresponding
parent model and sampling assumptions.

\subsection{Distribution-Specific Parameter Maps}

The Logistic and Gumbel distributions give different parameter maps:
\begin{align}
    X\sim\mathcal L(\mu,\beta)
    &\quad\Longrightarrow\quad
      \lambda_1=\mu,\qquad\lambda_2=\beta,
    \label{eq:logistic-lmom-map}
    \\
    X\sim\mathcal G(\mu,\beta)
    &\quad\Longrightarrow\quad
      \lambda_1=\mu+\omega\beta,\qquad\lambda_2=\beta\log2.
    \label{eq:gumbel-lmom-map}
\end{align}
Accordingly, the action-level estimates are
$\widehat Q(s,a)=\ell_{1,Q}(s,a)$ and
$\widehat\beta(s,a)=\ell_{2,Q}(s,a)$, while the candidate-residual fit uses
$\widehat\beta_g=\ell_{2,g}/\log2$ and
$\widehat\mu_g=\ell_{1,g}-\omega\widehat\beta_g$.
The population model has a common scale at each state; its finite-ensemble
estimates retain their queried-action argument. Median regression of these
action-level scale targets on states gives the learned predictor
$\beta_\theta(s)$.

\subsection{Why L-Moments Are Used Here}

Sample L-moments are linear combinations of order statistics, so individual
predictions enter linearly rather than through the powers used by variance
or kurtosis fitting. Extreme observations still contribute through their
ranks and magnitudes. The closed-form maps above provide a common fitting
procedure for Logistic critic locations and Gumbel candidate residuals.
The method uses $N,K\geq2$ and positive scales wherever a statistic appears
in a denominator; coincident observations yield a zero raw second L-moment.

\section{Median Regression and Conditional Targets}
\label{app:median-regression}
\label{app:median-of-means}

For an integrable target $Y$, the pinball loss
$\rho_\tau(u)=u(\tau-\mathbf1\{u<0\})$ has conditional population
minimizers equal to the conditional $\tau$-quantiles. In particular,
\begin{equation}
    \rho_{1/2}(u)=\frac12|u|,
    \qquad
    \arg\min_{v\in\mathbb R}
      \mathbb E[\rho_{1/2}(Y-v)\mid s]
    =\operatorname{Med}(Y\mid s),
    \label{eq:median-population-minimizer}
\end{equation}
where $\operatorname{Med}$ denotes the set of conditional medians.
For the actual target $y_V$ in Eq.~\ref{eq:integrated-target}, define
\begin{equation}
    m_V(s')\in\operatorname{Med}(y_V(s')\mid s').
    \label{eq:implemented-value-median}
\end{equation}
The conditioning includes the randomness in the sampled targets. Fixed networks
and any fixed candidate cache are held fixed in this conditional law.
The value network minimizes this median risk
within its function class. This defines the robust value target used by XCQL.

\paragraph{Fixed candidate actions.}
Lemma~\ref{lem:soft-value-target} gives
$\mathbb E[Y_V\mid s',a'_{1:K}]=\widetilde V_K(s')$ for shared residuals
and a Logistic law centered at $\widetilde V_K(s')$ for the independent-copy
target. Shared residuals have a separate conditional median. For example,
take $K=2$, $\beta=1$, and $(q_1,q_2)=(1,0)$. With
$D=g_2-g_1\sim\mathcal L(0,1)$,
\begin{equation}
    Y_V=\max(1+g_1,g_2)-\max(g_1,g_2)
    =\begin{cases}
       1,&D\leq0,\\
       1-D,&0<D<1,\\
       0,&D\geq1.
      \end{cases}
\end{equation}
For $0\leq y<1$, its CDF is
$\mathbb P(Y_V\leq y)=[1+\exp(1-y)]^{-1}<1/2$.
Consequently its unique median is $1$, while its mean is
$\log((e+1)/2)\simeq0.6201$. More generally,
\begin{equation}
    \min_jq_j\leq Y_V\leq\max_jq_j,
    \qquad
    |m-\widetilde V_K(s')|\leq\max_jq_j-\min_jq_j
    \label{eq:shared-target-range}
\end{equation}
for every conditional median $m$ of the shared target. The first bound
follows by adding the smallest or largest $q_j$ to $\max_jg_j$; the second
uses that both a median and the mean lie in the same interval. When all
$q_j$ coincide, the shared target equals that common value exactly.

\paragraph{Random candidate actions.}
Let $A=(a'_1,\ldots,a'_K)$ be iid draws from $\mu(\cdot\mid s')$, and
write $v_K(A)$ for Eq.~\ref{eq:mc-soft-value}. The ideal independent-copy
target, conditional only on $s'$, is a mixture with CDF
\begin{equation}
    \mathbb P(Y_V^{\mathrm{ind}}\leq v\mid s')
    =\mathbb E_{A\mid s'}\!
      \left[\frac{1}{1+\exp(-(v-v_K(A))/\beta(s'))}\right].
\end{equation}
Its median solves the equation obtained by setting this expression to
$1/2$. Its mean, and the shared target's mean, equal
$\mathbb E_{A\mid s'}[v_K(A)]$. Thus, median fitting estimates the
conditional mixture median specified by the sampling procedure.

For bounded $\bar Q$, the finite-candidate mean satisfies
\begin{equation}
    \mathbb E_{A\mid s'}[v_K(A)]
    \leq\beta(s')\log
      \mathbb E_{a'\sim\mu(\cdot\mid s')}
       \exp\!\left(\frac{\bar Q(s',a')}{\beta(s')}\right)
    =\bar V(s').
    \label{eq:finite-k-jensen}
\end{equation}
The inequality is Jensen's inequality for the logarithm. The strong law of
large numbers gives $v_K(A)\to\bar V(s')$ almost surely as $K\to\infty$;
boundedness of $\bar Q$ also gives convergence of the expectations.

\paragraph{Scale and critic fitting.}
The same median loss fits $\beta_\theta(s)$ to the distribution of
action-level L-scale estimates at that state. Its linear penalty reduces
the influence of large target residuals relative to squared loss. For the
critic's squared loss, the population minimizer is the conditional mean of
$y_Q$. Under the ideal residual marginals, this mean includes the temperature
shift in Eq.~\ref{eq:target-mean-shift}; the residual terms in the target
already contribute that shift. With a fixed candidate set and an independent
equal-scale Logistic target, its mean and median coincide. The implemented
shared-residual value update uses the median $m_V(s')$ defined above.

\section{Additional Ablation Studies Details and Results}
\label{sec:additional-ablation}

\paragraph{Temperature configurations.}
The value-learning setting in Table~\ref{tab:xcql_ablations} controls
the current- and successor-action residuals and the
variance-correction denominator.
The fixed setting uses $t_V \approx 0.3$:
\begin{equation*}
g_V(s,a)
=
\frac{t_V}{b_{\mathrm{raw}}(s,a)}g_{\mathrm{raw}}(s,a),
\qquad
\Delta_V(s,a)
=
\frac{\widehat{\sigma}^{2}(s,a)}{2Nt_V},
\end{equation*}
where $b_{\mathrm{raw}}$ is the critic-ensemble Logistic L-scale
and $\widehat{\sigma}^{2}$ is the empirical critic sample variance.
The successor Gumbel parameters are fitted to the rescaled
residuals, and the uncertainty network is trained on raw
ensemble-scale targets.
The adaptive setting uses ensemble-derived successor residuals,
the fitted successor Gumbel scale in the variance correction,
and the raw uncertainty-network prediction in the current-action
$\log N$ subtraction.

The CEP setting controls the label temperature in
Eq.~\ref{eq:deql-label}.
The fixed setting uses $t_P \approx 0.3$, and the adaptive
setting uses $\beta_\theta(s)$, obtained through the squareplus
transform with parameter $0.01$.
Both settings use the same candidate-score construction,
including its learned-scale variance correction.
The constants were calibrated once on Walker2d-medium-replay-v2
using 10,000 offline states with 16 cached candidates per state
from the frozen adaptive reference checkpoint:
$t_V$ is the median raw ensemble L-scale, and $t_P$ is the median
positive learned temperature.
CEP training follows value learning, with the critic, value,
uncertainty, and behavior diffusion networks frozen.

\paragraph{Classifier-guidance ablations.}
Table~\ref{tab:guidance_ablation} reports a guidance-strength sweep on HalfCheetah-medium-replay-v2. The mean normalized score
increases monotonically from $46.8$ to $53.7$ as $w_{\mathrm{cg}}$ increases
from $1$ to $6$, yielding a gain of $6.9$ points. The improvements become
smaller at higher guidance strengths, with $w_{\mathrm{cg}}=6$ achieving
the best performance among the tested values. These results support our
choice of $w_{\mathrm{cg}}=6$ for this dataset.

\begin{table*}[t]
\centering
\small
\caption{\textbf{Effect of classifier-guidance strength.}
Scores are reported over 5 random seeds.
\textbf{Bold} indicates the highest mean score.}
\label{tab:guidance_ablation}
\begin{tabular}{c|cccccc}
\toprule
$w_{\mathrm{cg}}$
& 1.0 & 2.0 & 3.0 & 4.0 & 5.0 & 6.0 \\
\midrule
Normalized score
& $46.8 \pm 0.8$
& $49.8 \pm 0.5$
& $51.3 \pm 0.6$
& $52.3 \pm 0.5$
& $53.0 \pm 0.5$
& $\mathbf{53.7 \pm 0.7}$ \\
\bottomrule
\end{tabular}
\end{table*}

\section{Empirical Assessment of the Modeling Assumptions}
\label{sec:xcql-assumption-diagnostics}

We examine the ensemble scales and constructed targets of XCQL through four
complementary diagnostics: state-conditioned ensemble scale
(Assumption~\ref{ass:dist}), temporal scale ratios
(Theorem~\ref{thm:logistic-bellman-target}), shared and independent
Gumbel targets (Lemma~\ref{lem:soft-value-target}), and finite-ensemble
residual distributions (Eq.~\ref{eq:logistic-target}). These diagnostics
measure scale variation, conditional-mean and median errors, and the
location and dispersion of the native estimator's residuals.

\paragraph{Experimental setup.}
We evaluate one frozen final XCQL checkpoint from each of the nine D4RL
locomotion datasets, selected at 500,000 value-learning updates. For each
dataset, we sample 2,048 in-dataset transitions and 128 anchor states using
fixed random streams. Each state has $K=16$ behavior-policy candidate
actions evaluated by $N=10$ critic heads. Estimator diagnostics use the
corresponding frozen behavior sampler, while controlled comparisons use a
common sampler within each dataset. The reported ranges summarize variation
across datasets, with one training run per dataset.

\begin{figure*}[p]
  \centering
  \includegraphics[
    width=\textwidth,
    height=0.82\textheight,
    keepaspectratio
  ]{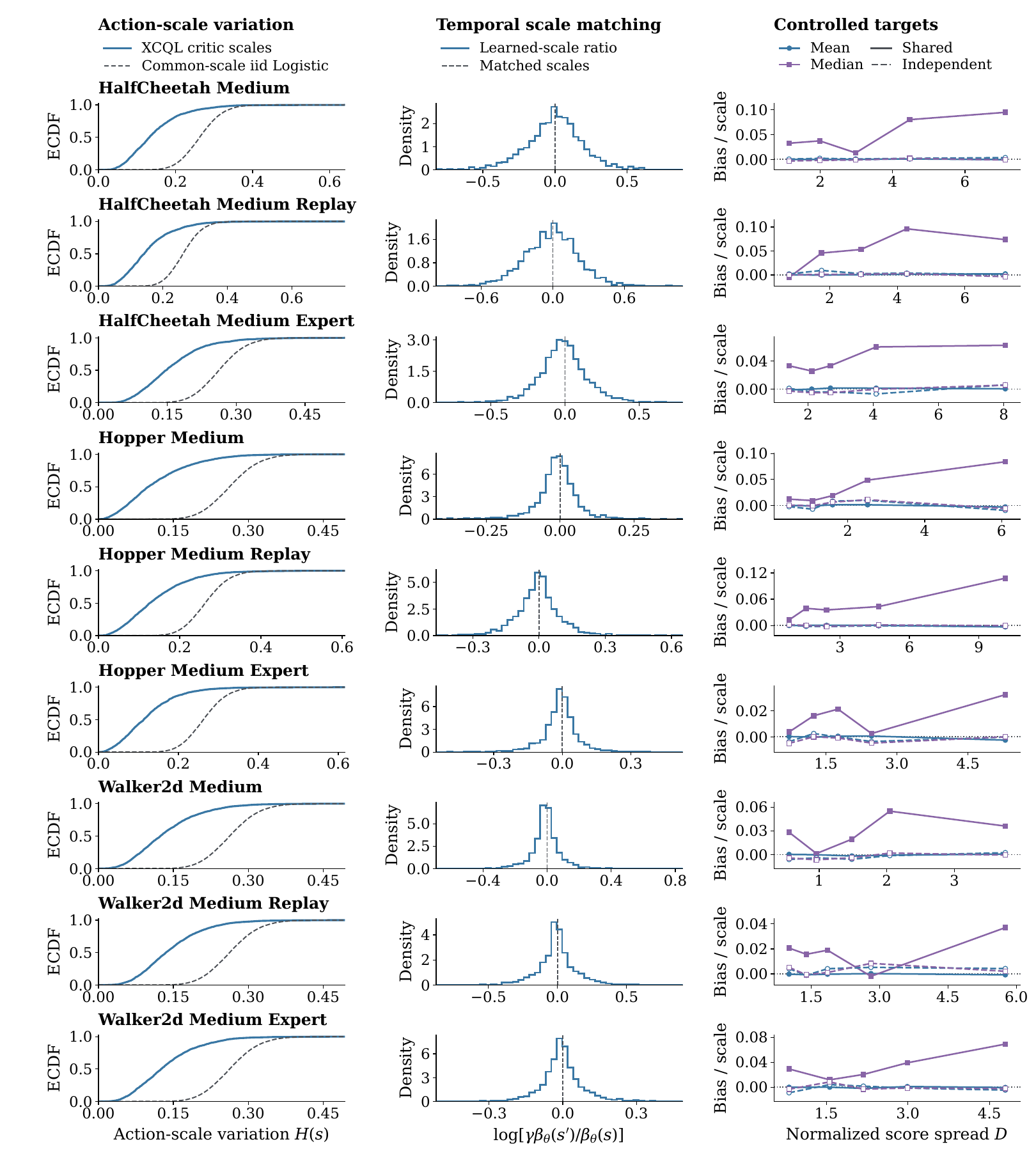}
  \caption{Empirical assessment of ensemble scales and
  residual sharing across nine D4RL locomotion
  datasets. Each dataset uses 2,048 transitions, 128 anchors, $N=10$
  critic heads, and $K=16$ candidates. Left: across-action coefficient
  of variation $H(s)$ of the raw second L-moments, compared with a
  matched common-scale iid Logistic reference, assessing the
  scale-homogeneity component of Assumption~\ref{ass:dist}.
  Center: $\log R_\theta$ on valid bootstrapped transitions, assessing
  the scale-matching condition in
  Theorem~\ref{thm:logistic-bellman-target}.
  Right: conditional mean and median errors for shared and independent
  Gumbel residuals versus normalized score spread
  $D=(\max_j q_j-\min_j q_j)/\beta_\theta(s)$, assessing the
  effect of residual sharing under Lemma~\ref{lem:soft-value-target}'s
  Gumbel model.
  Controlled comparisons use the same frozen candidate locations and
  10,000 trials per anchor. Results use one final checkpoint per dataset.}
  \label{fig:xcql-assumptions}
\end{figure*}

\paragraph{State-conditioned ensemble scale.}
Assumption~\ref{ass:dist} models ensemble residuals using a state-conditioned
distribution, motivating a shared population scale $\beta(s)$ and the
action-level estimates in Eq.~\ref{eq:l-scale}. We assess scale homogeneity by computing the raw
second L-moment $\ell_{2,Q}(s,a_j)$ for each candidate action and measuring
its coefficient of variation:
\begin{equation}
    H(s)
    \triangleq
    \frac{\operatorname{SD}_{j=1,\ldots,K}
        \bigl[\ell_{2,Q}(s,a_j)\bigr]}
    {K^{-1}\sum_{j=1}^{K}\ell_{2,Q}(s,a_j)},
\end{equation}
where the standard deviation across candidates uses divisor $K$. As shown
in Figure~\ref{fig:xcql-assumptions}, the dataset-level median of $H(s)$
ranges from $0.100$ to $0.148$. A matched common-scale iid Logistic
reference with the same $N$ and $K$ yields a median of $0.263$ over 20,000
synthetic states, providing a benchmark for finite-ensemble estimation
variability. The observed median is lower in all nine datasets, indicating
limited action-to-action variation in measured ensemble dispersion and
supporting a shared state-conditioned scale over behavior-policy candidates.

\paragraph{Temporal scale matching.}
The ideal identity in Theorem~\ref{thm:logistic-bellman-target} requires
$\gamma\beta(s')=\beta(s)$ for the two independent extremal residuals to
have a common scale. We measure the corresponding temporal ratio using
the learned positive predictor $\beta_\theta$ as a proxy for the population
scale:
\begin{equation}
    R_\theta(s,s')
    \triangleq
    \frac{\gamma\beta_\theta(s')}{\beta_\theta(s)}.
\end{equation}
On valid bootstrapped transitions, the dataset-level median of
$\log R_\theta$ ranges from $-0.015$ to $0.003$, with interquartile ranges
between $0.065$ and $0.291$. Moreover, $70.0$--$97.9\%$ of these transitions
satisfy $R_\theta\in[0.8,1.25]$. These ratios quantify the proximity to
scale matching and the remaining temporal variation in the learned
predictor across evaluated bootstrapped transitions.

\paragraph{Residual sharing under the Gumbel model.}
We assess residual reuse in the soft-value target of
Eq.~\ref{eq:value-target-main} through a controlled Gumbel experiment.
At each anchor, let $q_j$ denote the frozen candidate location scores and
set $b=\beta_\theta(s)$. We draw mutually independent
$u_j,v_j\sim\mathcal{G}(0,b)$ and compare
\begin{align}
    Y_{\mathrm{shared}}
    &=\max_j(q_j+u_j)-\max_j u_j,
    \\
    Y_{\mathrm{ind}}
    &=\max_j(q_j+u_j)-\max_j v_j,
    \\
    v_q
    &=b\log\left[\frac{1}{K}\sum_{j=1}^{K}
        \exp\left(\frac{q_j}{b}\right)\right].
\end{align}
The Gumbel-max identity gives conditional mean $v_q$ for both targets.
The independent-copy residual $Y_{\mathrm{ind}}-v_q$ is exactly Logistic
with median zero, providing a reference for assessing the conditional
median under residual sharing. We use 10,000 paired trials per anchor and
condition, normalize errors by $b$, and compute conditional means and
medians at each anchor before aggregation.

Across datasets, the average conditional mean error ranges from $-0.0004$
to $0.0009$ for shared residuals and from $-0.0030$ to $0.0037$ for
independent copies. The corresponding average conditional median errors
are $0.0154$--$0.0524$ and $-0.0027$--$0.0032$, respectively. The mean
absolute conditional median error is $0.0551$--$0.0852$ for shared
residuals and $0.0137$--$0.0180$ for independent copies. These results
reproduce conditional-mean cancellation under the controlled Gumbel model
and quantify the median shift associated with residual reuse. Figure~\ref{fig:xcql-assumptions}
reports both errors against the candidate-score spread relative to the
Gumbel scale.

\begin{figure*}[p]
  \centering
  \includegraphics[
    width=\textwidth,
    height=0.82\textheight,
    keepaspectratio
  ]{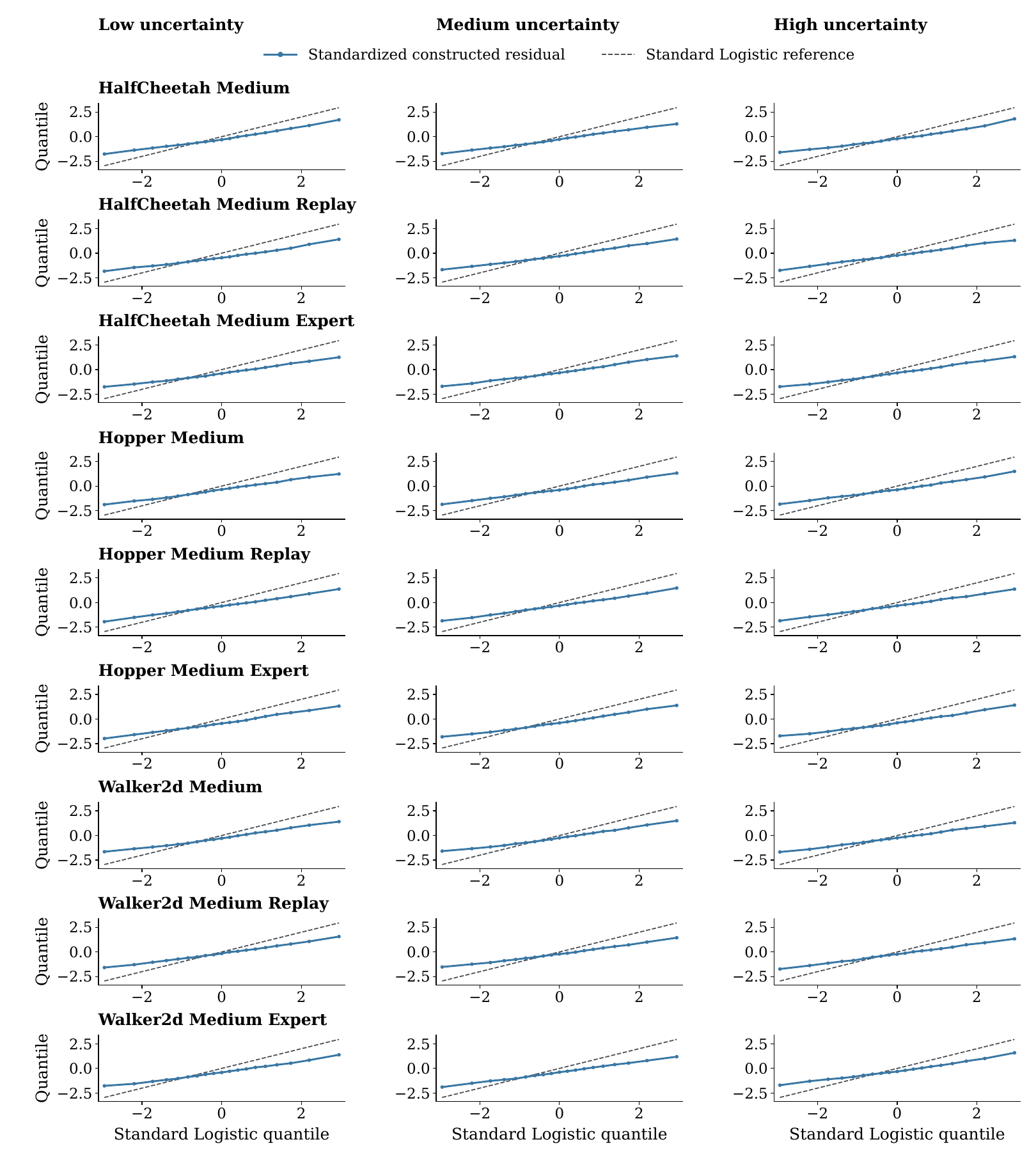}
  \caption{Finite-ensemble calibration of the constructed transition
  residual across the same nine datasets. The native residual
  $\varepsilon_{\mathrm{native}}
  =\gamma m\widehat{g}(s')
  -\widetilde g_\theta(s,a)$
  is divided by the raw current-action critic L-scale. Horizontal
  coordinates are fixed standard Logistic quantiles, and the reference
  line is the identity. Low-, medium-, and high-uncertainty groups are
  defined by within-checkpoint learned-scale tertiles. Quantile
  probabilities range from $0.05$ to $0.95$ in increments of $0.05$;
  no group is empirically recentered or rescaled. The plots assess
  across-transition calibration of the implemented residual relative
  to the ideal Logistic model in Eq.~\ref{eq:logistic-target}.
  Results use one final checkpoint per dataset.}
  \label{fig:xcql-residual-qq}
\end{figure*}

\paragraph{Finite-ensemble Logistic calibration.}
Figure~\ref{fig:xcql-residual-qq} evaluates the constructed transition
residual
$\varepsilon_{\mathrm{native}}
=\gamma m\widehat{g}(s')
-\widetilde g_\theta(s,a)$,
where $m$ is the bootstrap mask and the residuals follow the native
implementation. For $m=0$, the residual contains only the current-action
term. We divide it by the raw current-action critic L-scale
$\ell_{2,Q}(s,a)$ and compare it with the fixed standard Logistic
distribution, without empirical recentering or rescaling. There are
18,418 valid residuals among the 18,432 selected transitions.
Dataset-level medians range from $-0.414$ to $-0.202$, and the reported
distances to the standard Logistic CDF range from $0.170$ to $0.209$.
The interquartile ranges are $1.166$--$1.262$, below the Logistic reference
$2\log 3\simeq2.197$ in all nine datasets. The native residuals thus have
a negative location offset and a narrower central spread than the
reference. Within-checkpoint predictor tertiles further characterize
these location and spread differences across uncertainty levels.

\paragraph{Scale choices in the diagnostics.}
The native estimator uses $\beta_\theta(s)$ in the current-action residual
and the candidate-residual Gumbel scale in the variance-adjustment denominator.
The raw-scale diagnostic variant uses the action-level critic L-scale in
both places. Both variants retain the empirical critic variance. The native
residual plots characterize the first estimator, with normalization by the
raw current-action L-scale as specified above. The scale diagnostics measure
action-to-action and temporal variation, the controlled comparisons quantify
mean cancellation and the median effect of residual reuse, and the native
residual plots report the resulting location and dispersion.

\end{document}